\documentclass[sigconf]{acmart}
\AtBeginDocument{%
  }

\newcommand{\rev}[1]{{\color{black}#1}} 

\setcopyright{acmlicensed}
\copyrightyear{2027}
\acmYear{2027}
\acmDOI{XXXXXXX.XXXXXXX}
\acmConference[HRI '27]{2027 ACM/IEEE International Conference on Human-Robot Interaction}{March 8--12, 2027}{Santa Clara, CA, USA}
\acmISBN{978-1-4503-XXXX-X/2027/03}

\usepackage{pdfpages}
\usepackage{soul}
\usepackage{xcolor}
\usepackage{tcolorbox}
\tcbuselibrary{breakable}
\usepackage{booktabs}
\usepackage{tabularx}
\usepackage{rotating}
\usepackage{array}
\usepackage{makecell}
\usepackage{microtype}
\usepackage{booktabs} 
\usepackage{tabularx} 
\usepackage{longtable}
\usepackage{xcolor} 
\usepackage{tikz} 
\usetikzlibrary{positioning,calc}
\usepackage{enumitem}
\usepackage{eso-pic}
\AddToShipoutPictureFG{\AtPageLowerLeft{\put(\LenToUnit{0.5\paperwidth},\LenToUnit{0.45cm}){\makebox[0pt][c]{\footnotesize\color{red}\textbf{Revised version, accepted to HRI 2027 --- to be updated.}}}}}

\begin{document}

\title[Robot to Elicit Resilience Reflection for Individuals Living with Cognitive Decline]{Robot to Elicit Resilience Reflection for \\Individuals Living with Cognitive Decline}
\author{Long-Jing Hsu}
\authornote{Both authors contributed equally to this research.}
\email{longjing@umich.edu}
\affiliation{%
  \department{Michigan Institute for Data and AI in Society (MIDAS)}
  \institution{University of Michigan}
  \city{Ann Arbor}
  \state{Michigan}
  \country{United States}
}

\author{Josue Xavier Torres-Fonseca}
\authornotemark[1]
\email{josuetf@umich.edu}
\affiliation{%
  \department{Computer Science and Engineering}
  \institution{University of Michigan}
  \city{Ann Arbor}
  \state{Michigan}
  \country{United States}
}

\author{Janice Bays}
\email{jbays@daanow.org}
\affiliation{%
  \institution{Dementia Action Alliance (DAA)}
  \city{Bloomington}
  \state{Indiana}
  \country{United States}
}

\author{Joyce Chai}
\affiliation{%
  \department{Electrical Engineering and Computer Science}
  \institution{University of Michigan}
  \city{Ann Arbor}
  \state{Michigan}
  \country{United States}
}

\author{Patricia Alves-Oliveira}
\affiliation{%
  \department{Robotics}
  \institution{University of Michigan}
  \city{Ann Arbor}
  \state{Michigan}
  \country{United States}
}

\renewcommand{\shortauthors}{Hsu and Torres-Fonseca et al.}

\begin{abstract}
  

A diagnosis of cognitive impairment can challenge one’s identity, relationships, and engagement in meaningful activities, underscoring the importance of supporting resilience--- the capacity to adapt to adversity while sustaining a meaningful and valued way of life. To support resilience reflection, we present ReMI, an embodied conversational robot system that detects user statements on coping while encouraging reflection on past challenges and adaptive strategies using coherent, tone-appropriate, well-timed dialogue. Developed iteratively with dementia experts and people living with cognitive impairment, ReMI integrates these components into a unified HRI system designed to facilitate reflection on personal resilience. We found that our structured resilience-oriented dialogue manager 
improved conversation-level timing and trajectory relative to unstructured, end-to-end prompting,
while lab and in-home deployments showed that ReMI elicited resilience-related discussion around relationships, internal adaptation, and external adaptation.  
\end{abstract}

\ccsdesc[500]{Computer systems organization~Robotics}
\ccsdesc[500]{Human-centered computing~Interactive systems and tools}
\ccsdesc[300]{Human-centered computing~Empirical studies in HCI}
\ccsdesc[300]{Human-centered computing~Natural language interfaces}
\keywords{Resilience, Human-Robot Interaction, Conversational Robots, Social Robots, Cognitive Impairment, MCI, Dementia}



\maketitle

\begin{figure}[!t]
    \centering
        \includegraphics[width=0.32\linewidth, trim={0 300 0 300}, clip]{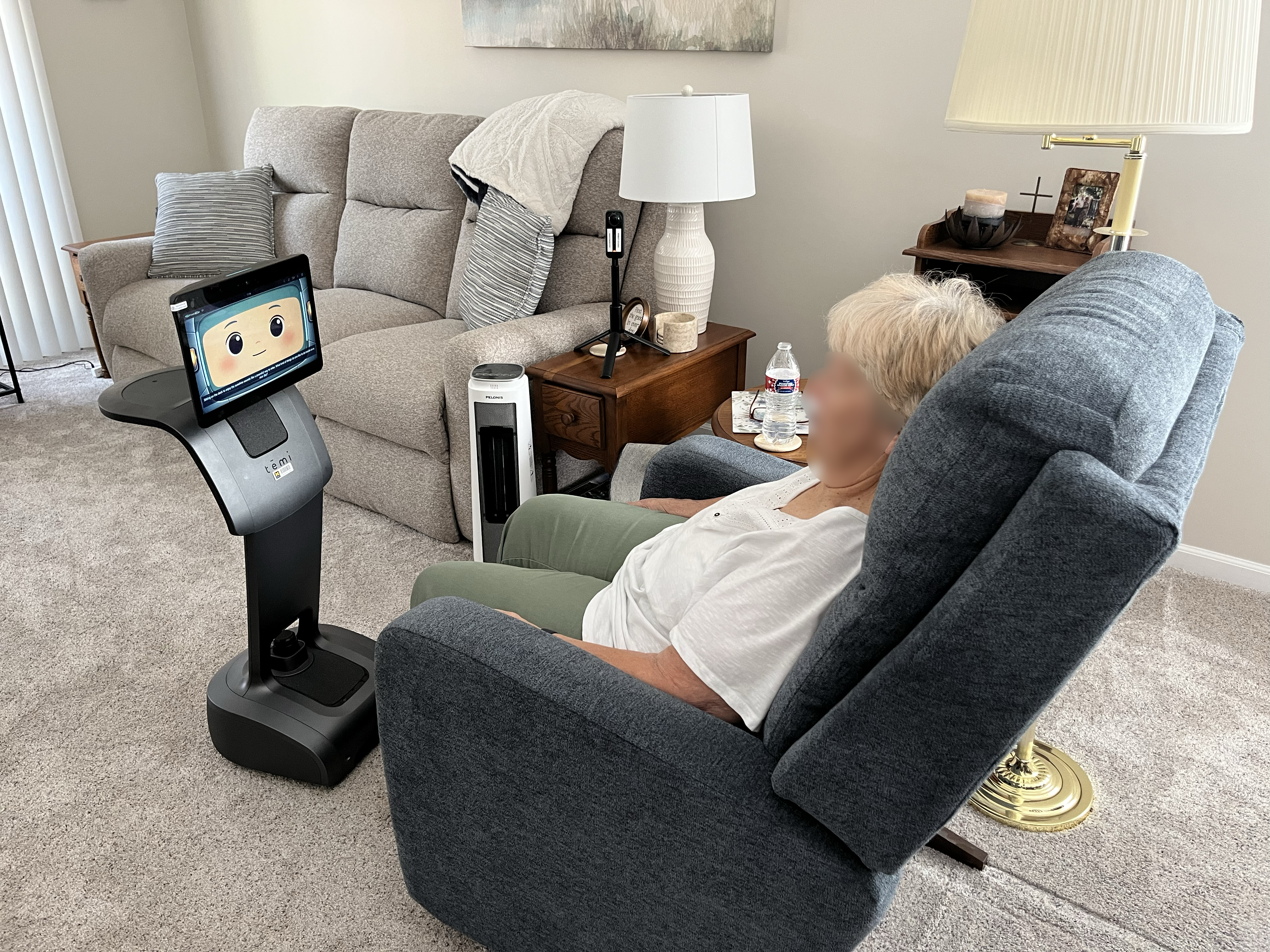}
    \includegraphics[width=0.32\linewidth, trim={0 1250 0 1000}, clip]{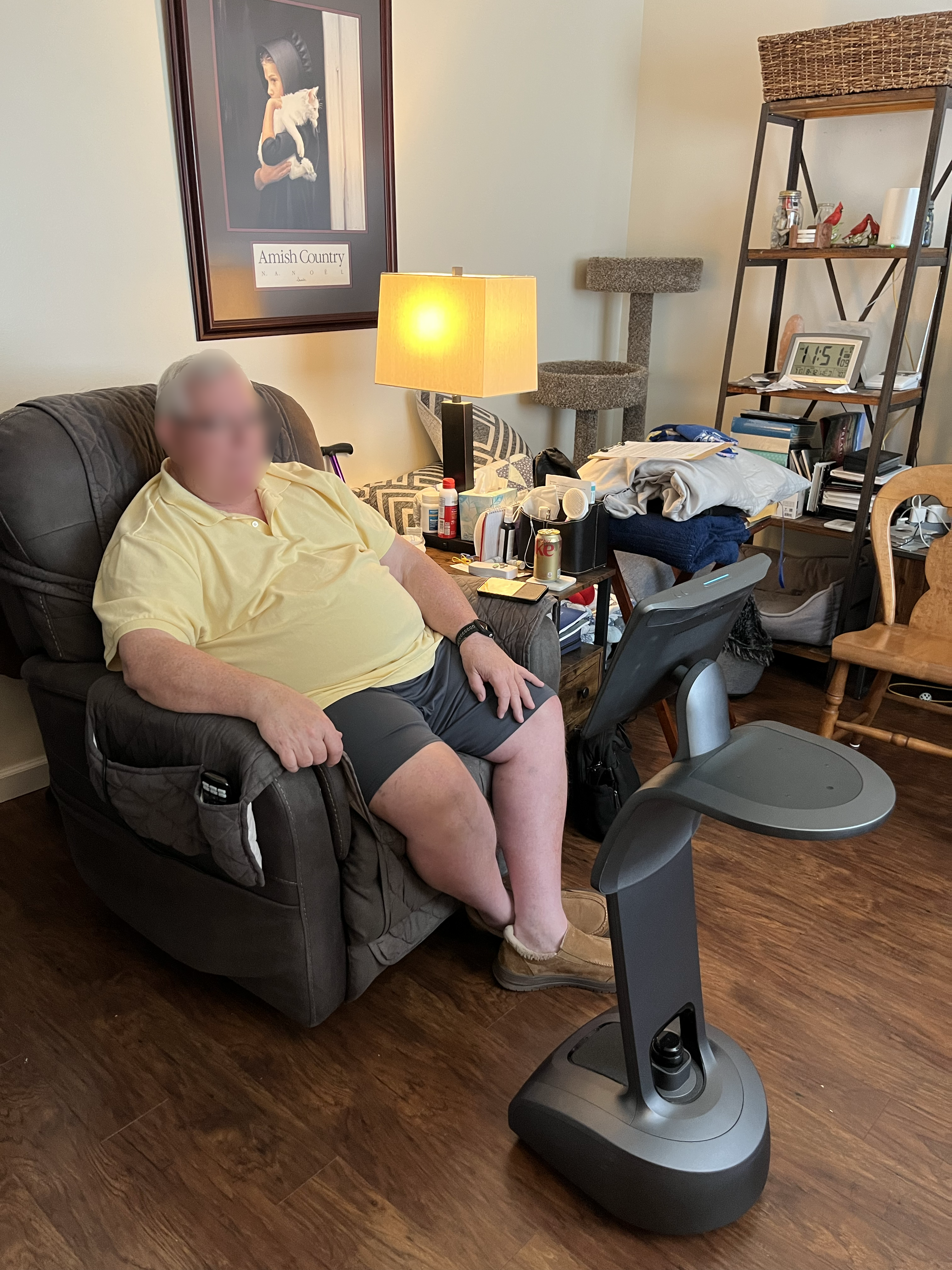}
    \includegraphics[width=0.32\linewidth, trim={0 300 0 300}, clip]{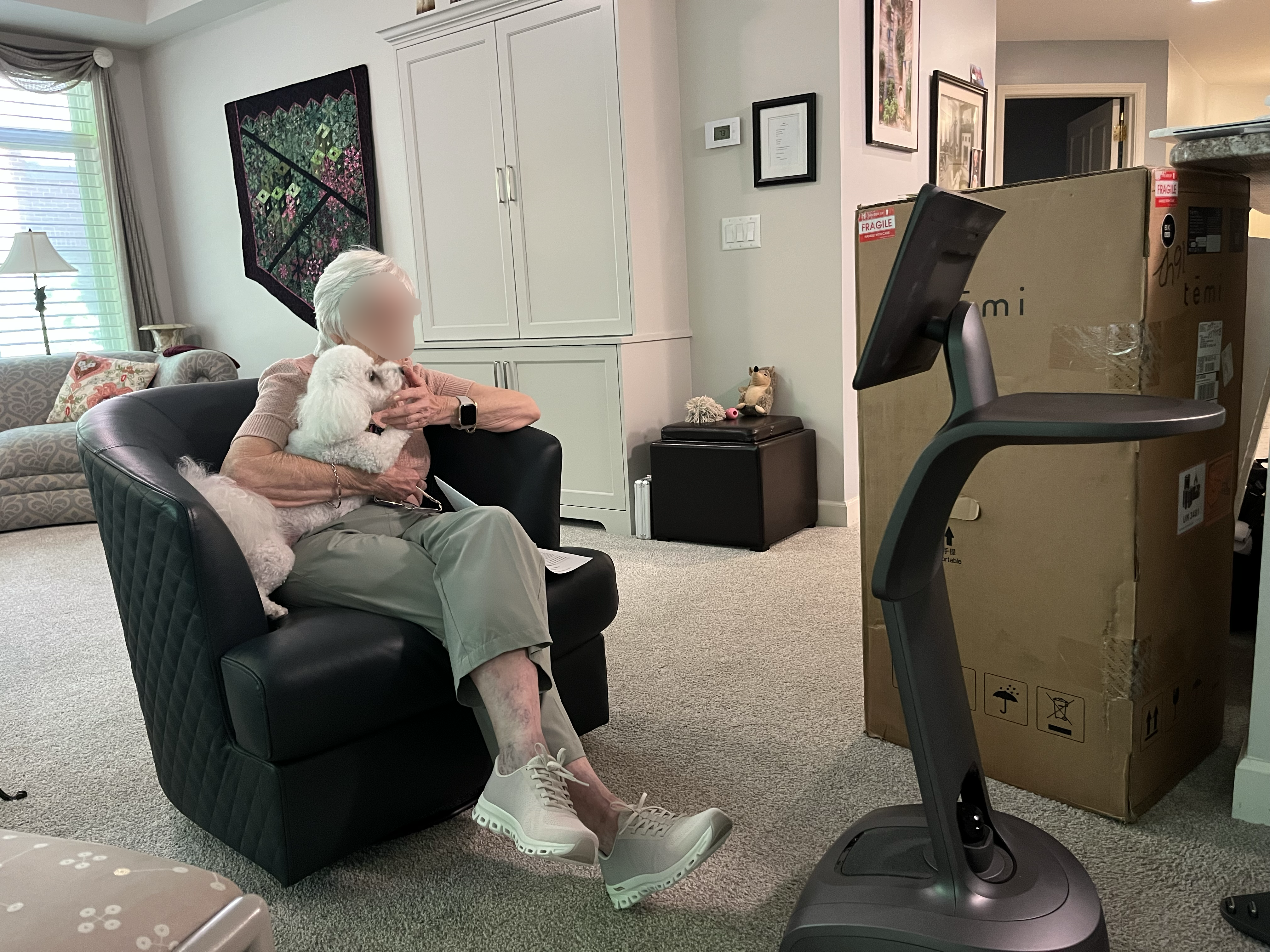}    
    \vspace{-0.25cm}
    \Description{Three photographs of the ReMI robot in participants' homes. In each,
a person seated in their own living space is in conversation with a small wheeled
robot whose screen displays an animated face.}
    \caption{ReMI system interacting with individuals living with cognitive decline during in-home deployments.}
    \vspace{-0.5cm}
    \label{fig:Image of participants interacting with robots}
\end{figure}



\begin{table*}[t]
    \centering
    \caption{Five-stage Design Thinking process used to develop and iteratively refine ReMI's system requirements and technical mechanisms \cite{dschool2010designthinking,auernhammer2021origin}.}
    \label{table:timeline}
    \small
    \Description{Five-stage Design Thinking process for ReMI.
    The columns show Empathize, Define, Ideate, Prototype, and Test.
    Representative visuals show a video-call interview for Empathize,
    an affinity-mapping board for Define, a person constructing a
    cardboard prototype for Ideate, two people interacting with ReMI
    for Prototype, and evaluation sessions with participants and ReMI
    for Test. The rows summarize activities and resulting design
    outcomes across the five stages.}
    \footnotesize
    \renewcommand{\arraystretch}{0.95}
    \setlength{\tabcolsep}{2.5pt}
    \setlength{\fboxsep}{2pt}

    \begin{tabularx}{\textwidth}{@{}
    p{0.075\textwidth}
    *{5}{>{\centering\arraybackslash}X}
    @{}}
    \toprule
    & \textbf{STAGE 1: EMPATHIZE}
    & \textbf{STAGE 2: DEFINE}
    & \textbf{STAGE 3: IDEATE}
    & \textbf{STAGE 4: PROTOTYPE}
    & \textbf{STAGE 5: TEST} \\
    \midrule

    &
    \includegraphics[height=1.5cm,keepaspectratio, trim=5cm 0cm 5cm 0cm,
    clip]{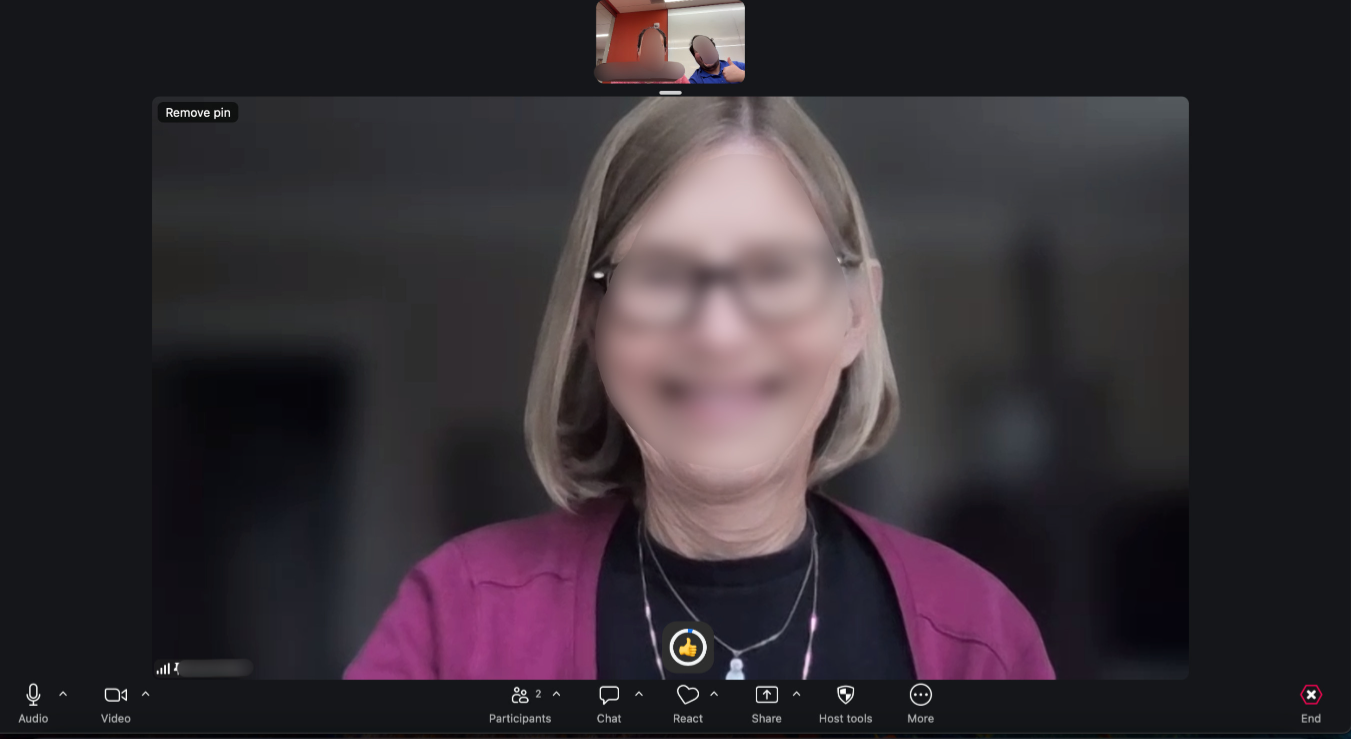}
    &
    \includegraphics[height=1.5cm,keepaspectratio]{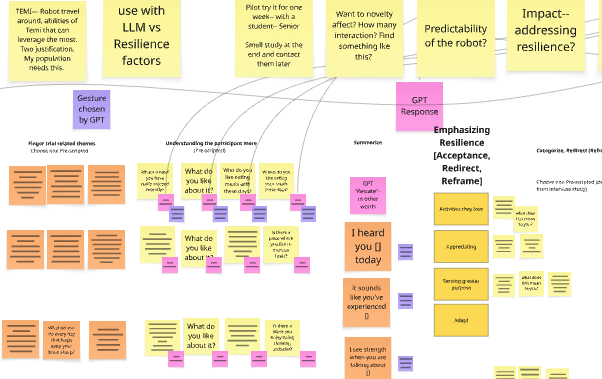}
    &
    \includegraphics[height=1.5cm,keepaspectratio]{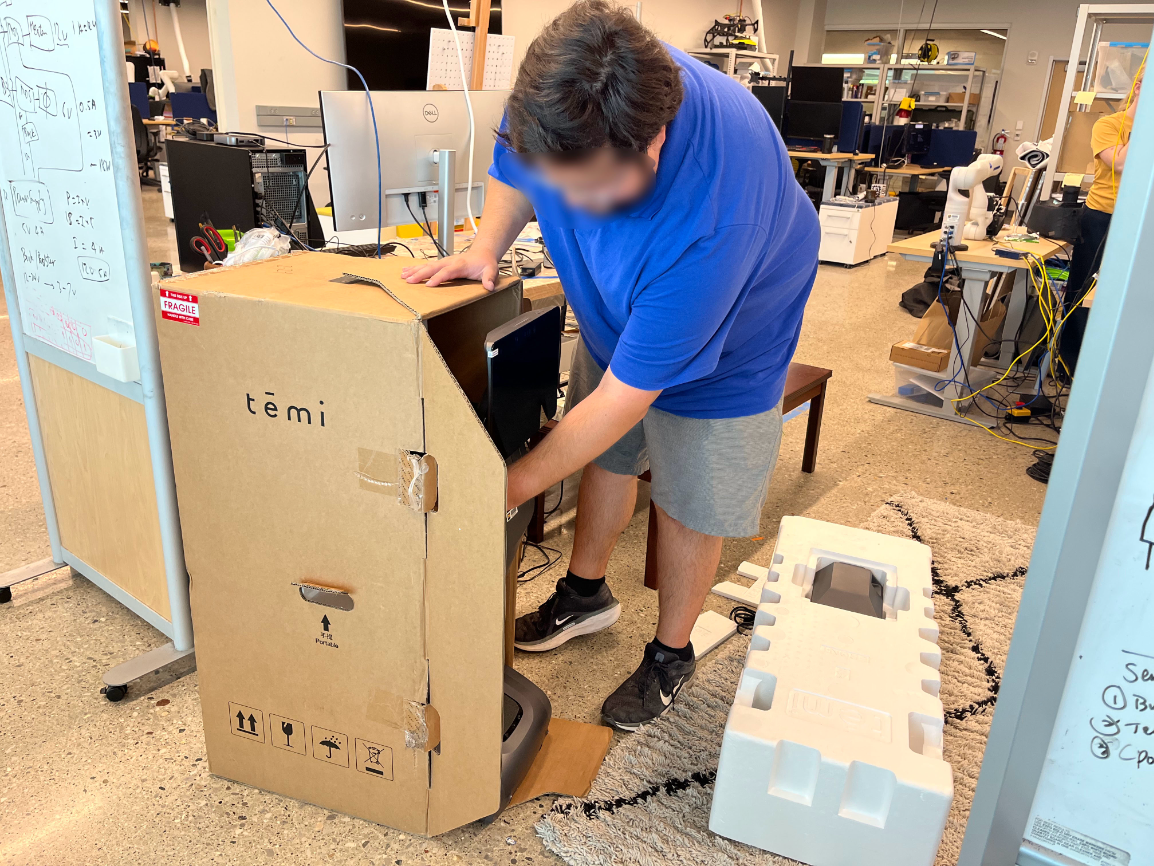}
    &
    \includegraphics[height=1.5cm,keepaspectratio, trim=0cm 0cm 5cm 0cm,
    clip]{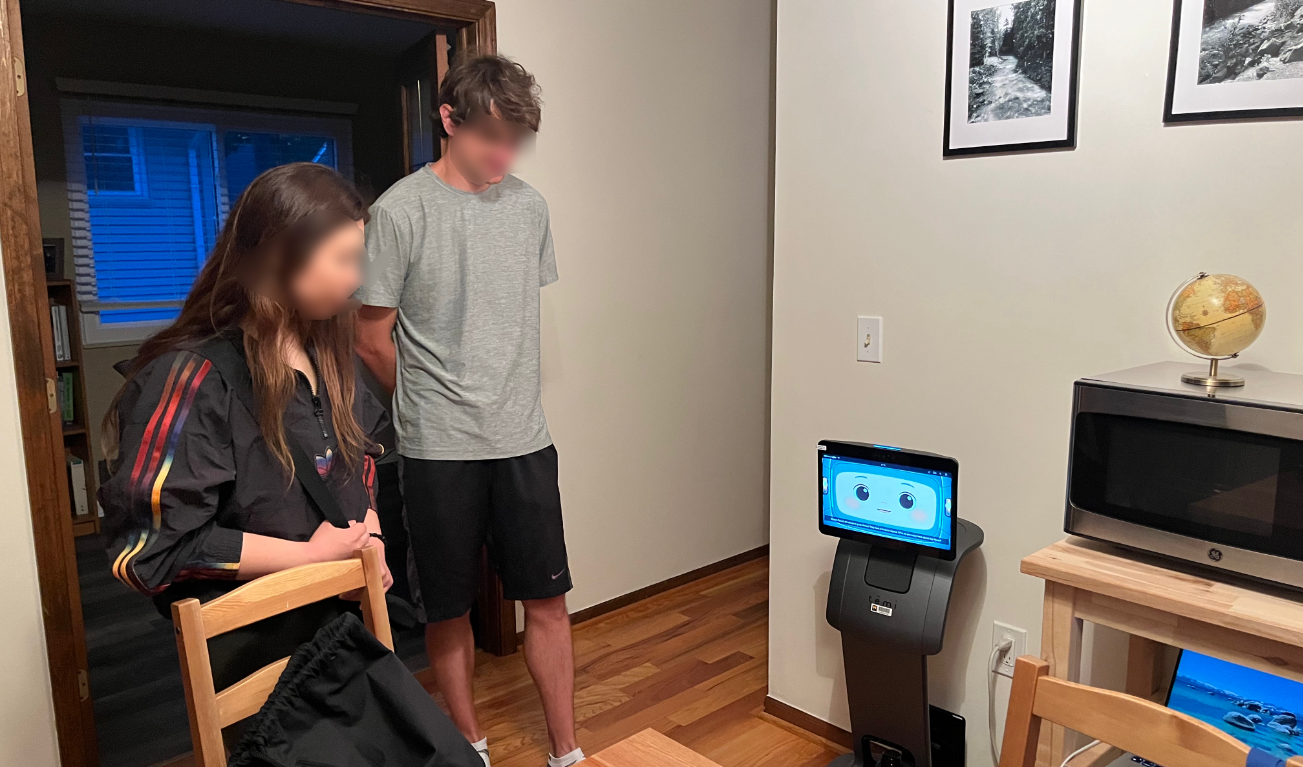}
    &
    \includegraphics[height=1.5cm,keepaspectratio]{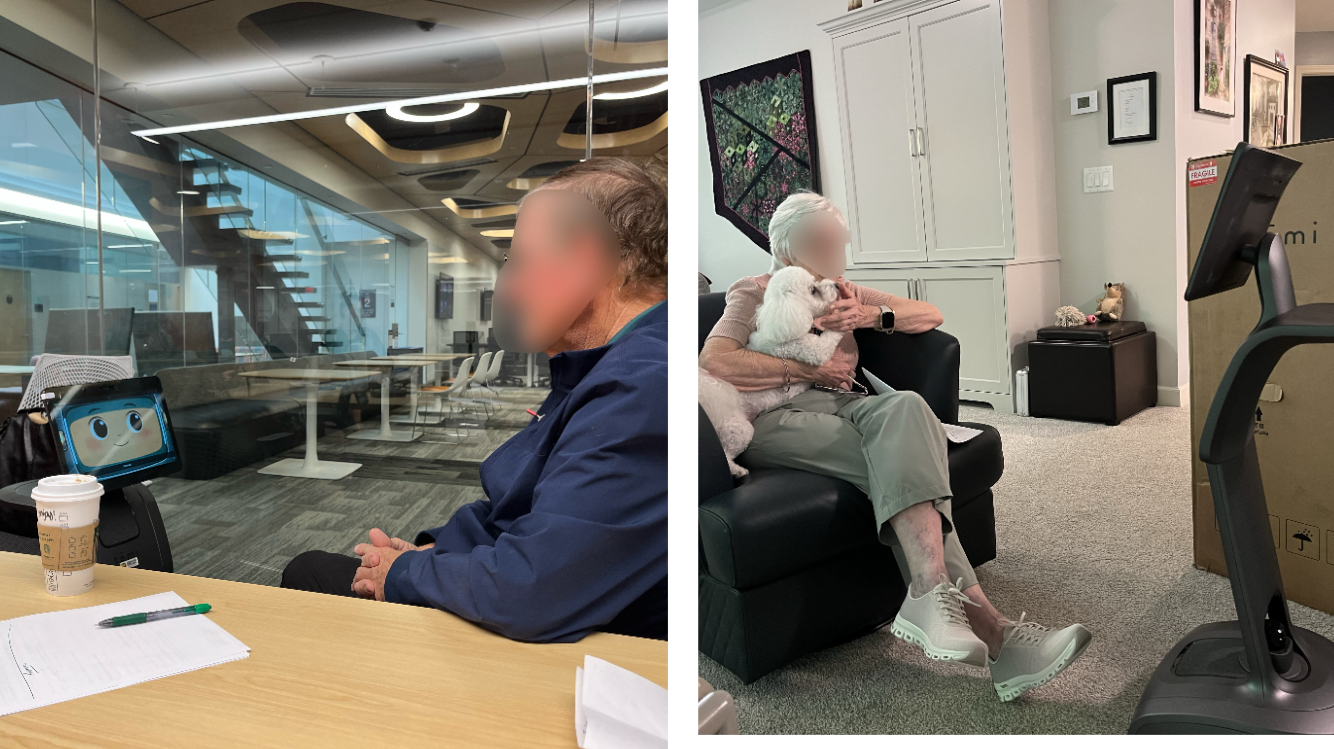}
    \\
    \midrule

        \textbf{DESIGN EVIDENCE \& ACTIVITIES}
        &
        \begin{itemize}[
            leftmargin=*,
            nosep,
            topsep=0pt,
            partopsep=0pt,
            parsep=0pt
        ]
            \item Interviews with 10 dementia-care experts and 14 individuals living with cognitive decline
            \item Expert dialogue annotations
        \end{itemize}
        &
        \begin{itemize}[
            leftmargin=*,
            nosep,
            topsep=0pt,
            partopsep=0pt,
            parsep=0pt
        ]
            \item Brainstormed system requirements from stakeholder findings
            \item Defined three resilience forms and corresponding reflection strategies
        \end{itemize}
        &
        \begin{itemize}[
            leftmargin=*,
            nosep,
            topsep=0pt,
            partopsep=0pt,
            parsep=0pt
        ]
            \item Explored autonomous conversational behaviors and embodied cues (e.g., nods, facial expressions, movements)
        \end{itemize}
        &
        \begin{itemize}[
            leftmargin=*,
            nosep,
            topsep=0pt,
            partopsep=0pt,
            parsep=0pt
        ]
            \item Implemented ReMI on Temi 
            \item Conducted two pilot studies: healthy 30 yrs old and 91 yrs old living with MCI
            \item Reviewed simulated interactions with expert co-author
        \end{itemize}
        &
        \begin{itemize}[
            leftmargin=*,
            nosep,
            topsep=0pt,
            partopsep=0pt,
            parsep=0pt
        ]
            \item Conducted simulation testing of 80 pairs
            \item Conducted seven lab case studies
            \item Conducted three in-home case studies
        \end{itemize}
        \\
        \midrule

        \textbf{SYSTEM REQUIREMENTS \& TECHNICAL OUTCOMES}
        &
        \begin{itemize}[
            leftmargin=*,
            nosep,
            topsep=0pt,
            partopsep=0pt,
            parsep=0pt
        ]
            \item Collected potential resilience-related conversational cues and examples of reflective responses
        \end{itemize}
        &
        \begin{itemize}[
            leftmargin=*,
            nosep,
            topsep=0pt,
            partopsep=0pt,
            parsep=0pt
        ]
            \item Operationalized three forms of resilience and defined corresponding reflection strategies
                  (\ref{techoutcome})
        \end{itemize}
        &
        \begin{itemize}[
            leftmargin=*,
            nosep,
            topsep=0pt,
            partopsep=0pt,
            parsep=0pt
        ]
            \item Integrated resilience recognition with reflective dialogue
                  (\ref{techoutcome})
            \item Incorporated autonomous embodied behaviors
                  (\ref{motionandfacial})
        \end{itemize}
        &
        \begin{itemize}[
            leftmargin=*,
            nosep,
            topsep=0pt,
            partopsep=0pt,
            parsep=0pt
        ]
            \item Developed a flexible, user-led dialogue management framework
                  (\ref{dialoguemanager})
            \item Fine-tuned the dialogue manager for \textit{coherence},
                  \textit{tone}, and \textit{timing}
                  (\ref{dialoguemanager})
        \end{itemize}
        &
        \begin{itemize}[
            leftmargin=*,
            nosep,
            topsep=0pt,
            partopsep=0pt,
            parsep=0pt
        ]
           \item Structured dialogue improved timing and trajectory over monolithic prompting (\ref{systemevaluation}).
           \item Demonstrated feasibility of resilience-oriented conversations in lab and home (\ref{humanstudy}).
        \end{itemize}
        \\
        \bottomrule
    \end{tabularx}
\end{table*}
\section{Introduction}


Receiving a diagnosis of mild cognitive impairment (MCI) or dementia can be a life-changing experience that can shift how individuals see themselves-- shifting attention from who they have been toward feared futures of a ``shrinking brain,'' loss of competence and independence, and stigmatized identities \cite{xanthopoulou2019subjective, benbow2012dementia}. MCI involves measurable cognitive decline beyond normal aging while largely preserving independence in everyday activities \cite{anderson2019state,knopman2014mild}, whereas dementia involves more severe impairment that interferes with daily functioning \cite{knopman2014mild}. Beyond these cognitive and functional changes, both diagnoses can reshape individuals' self-perception, social roles, and sense of identity \cite{harper2019healthcare,scott2022changing}. Adapting to these changes therefore involves not only managing cognitive decline but also navigating changes in identity, autonomy, and everyday life.
One process that may support such adaptation is \textbf{resilience}, defined as \textit{the capacity to navigate adversity while maintaining meaningful engagement in everyday life \cite{fletcher2013psychological}}. 
Resilience is dynamic and involves recognizing and drawing upon personal strengths, coping strategies, relationships, and sources of meaning as circumstances change \cite{windle2023have,resnick2014resilience,lavretsky2014resilience}.

Individuals experiencing cognitive decline may retain strengths and coping resources, including social and emotional capacities such as kindness and humor; however, stigma and reduced social opportunities can make it more difficult for them to draw upon and express these strengths \cite{jackman2024participatory}. This creates an opportunity for interventions that help individuals identify and reflect on strengths they already possess. Strength-based interventions suggest that guided reflection on past experiences can help individuals identify strengths they have already demonstrated \cite{tsiflikioti2023enhancing}, and even brief, structured interventions can increase awareness of existing strengths \cite{bu2019single,bannon2025potential}. Conversational social robots may offer a promising modality for facilitating this process: their physical embodiment and non-verbal social cues, such as eye contact, gestures, and real-time interaction, \rev{may foster greater social engagement than virtual robots \cite{nishio2021effects} and} may create a non-judgmental setting in which individuals can articulate personal strengths and reflect on the resources that support their resilience \cite{li2015benefit,randall2023realizing,nakamura2022effect,hung2021exploring}. \rev{Rather than replacing human relationships and care networks, such a robot can gently nudge individuals to draw on their existing strengths and familiar resilience strategies in everyday life, reinforcing their own resilience resources and human connections.}



To support individuals with cognitive impairment recognizing and articulating the resilience resources they already possess, we developed \textbf{ReMI} (\textbf{Re}silience \textbf{M}odel for \textbf{I}ndividuals with cognitive impairment), a physically embodied conversational robot system designed to support resilience-oriented reflection \rev{on the meaning of lived experiences rather than memory accuracy} (Figure~\ref{fig:Image of participants interacting with robots}). 
We evaluate the framework through two research questions: 
\begin{enumerate}
\item \textit{To what extent does explicit dialogue orchestration affect coherence, tone, and conversation-level timing in resilience-focused interactions?}
\item \textit{How do people living with cognitive decline engage with a resilience-reflective conversational robot?}
\end{enumerate}

This paper presents and evaluates ReMI, an embodied conversational robot designed to autonomously conduct personalized, resilience-oriented conversations with individuals living with cognitive impairment. We make three contributions: \textbf{(1)} system requirements for resilience-oriented conversational HRI, informed by dementia experts and people living with cognitive impairment; 
\textbf{(2)} ReMI, a resilience-aware embodied conversational system that separates conversation-level orchestration from turn-level language generation; 
and \textbf{(3)} empirical systems knowledge about this division of responsibility, showing that explicit orchestration shapes conversation-level timing and trajectory, while lab and in-home deployments show how the architecture operates with people living with cognitive decline.

\section{Background}
\subsection{Robots for Cognitive Impairment}
Conversational and socially assistive robots have been explored to support people living with cognitive impairment across cognitive, therapeutic, and social domains. 
Existing systems support independence through task-oriented assistance, including reminders, everyday tasks, question-answering, and medication support \cite{pradhan2020use,beh2022alexa,mahmood2025voice}, as well as cognitive training \cite{bouzida2024carmen,yuan2021systematic,catricala2025exploiting,vogan2020robots}, cognitive assessment \cite{pou2020conversational}, and detection of speech-based indicators of cognitive impairment \cite{perumandla2025developing}. Other work has explored reminiscence \cite{ito2025rimer,shimoyama2025conversational,hsu2025bittersweet}, meaning-centered reflection \cite{hsu2024let}, companionship and social connectedness \cite{vsabanovic2013paro,broadbent2023enhancing,broadbent2024elliq}, and socially assistive robots targeting dementia-related behavioral symptoms and quality of life \cite{cruz2024framework}.
These systems demonstrate the potential of robots to support the everyday needs of individuals living with cognitive decline, but their interactions are often structured around predefined tasks such as cognitive assessment \cite{pou2020conversational}, reminiscence \cite{shimoyama2025conversational}, or semi-structured reflection combining scripted and LLM-generated questions \cite{hsu2024let}. Resilience-oriented reflection presents a different interaction objective and requires a system specifically designed around that goal. Although advances in conversational AI enable increasingly flexible dialogue \cite{deng2025proactive}, general-purpose LLMs may lack knowledge and reasoning tailored to specialized domains \cite{li2026memorization}, while reliance on third-party LLM services raises privacy concerns when sensitive health information is discussed \cite{li2026memorization}. 
This creates an opportunity for social robots that can support resilience through contextually grounded, domain-aware interactions while protecting personal information.

\begin{figure*}
  \includegraphics[width=.8\textwidth]{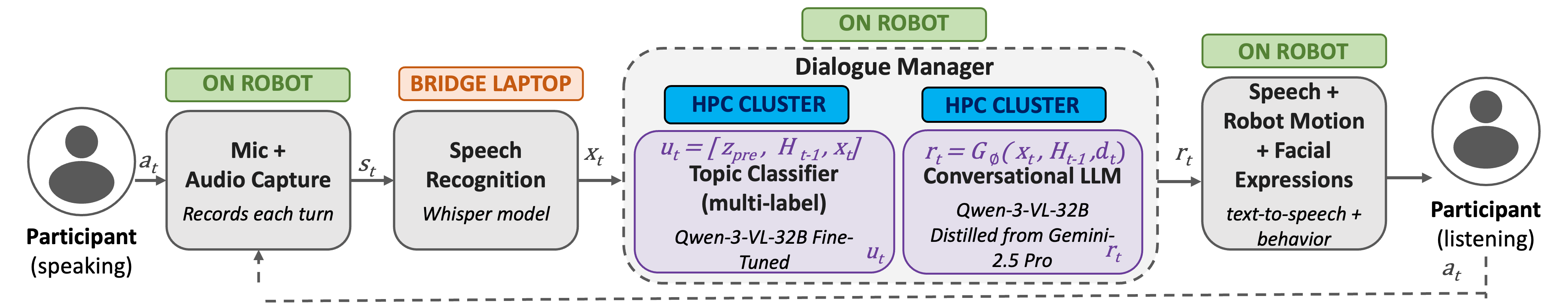}
  \Description{System diagram of ReMI's conversational pipeline. From left to right, a
participant speaks to the robot, where a microphone records the audio.
Speech recognition is performed on a bridge laptop using Whisper. The
transcribed utterance is then processed by the dialogue manager, which uses
a multi-label topic classifier followed by a conversational language model
running on an HPC cluster. The generated response is returned to the robot,
which produces speech together with robot motion and facial expressions for
the participant. A feedback path indicates that this process repeats across
successive conversational turns.
}
  \caption{Overview of the framework that illustrates the robot's conversational process described in Sec.~\ref{techoutcome}.}
  \label{fig:Framework}
\end{figure*}

\subsection{LLM-Based Dialogue in HRI}
Recent advances in LLMs have enabled conversational robots to support more flexible, contextual, and adaptive interactions \cite{wang2026we,cao2026reframing}. Prior work has explored multi-turn dialogue and memory for conversational continuity and personalization \cite{yi2025survey,tan2025prospect}, context-sensitive dialogue modeling \cite{su2019attention}, conversational grounding through domain and dialogue knowledge \cite{jokinen2025towards}, and external-knowledge grounding and faithfulness \cite{fan2024survey,sticha2024advancing}. HRI research has also examined user enjoyment \cite{janssens2025online} and trust \cite{ye2023improved} as interaction outcomes. These approaches provide important building blocks for adaptive dialogue, but leave open how to integrate them to support resilience-oriented reflection for people with cognitive impairment. Existing dialogue frameworks characterize conversational structures and implementation approaches \cite{berzuk2022more, manaseryan2025rrsds}, but do not address resilience-oriented interaction or its validation with people living with cognitive impairment. This motivates a system that integrates resilience recognition, reflective dialogue generation, privacy-sensitive processing, and interaction strategies grounded in population needs.

\section{The ReMI System}\label{techoutcome}

\subsection{Iterative System Design Process}\label{DesignProcess}
We adapted a five-stage human-centered design process from Design Thinking~\cite{dschool2010designthinking,auernhammer2021origin} to translate stakeholder input into system requirements, technical mechanisms, and evaluation criteria for ReMI (Table~\ref{table:timeline}).

\subsection{System Description}
ReMI was implemented as a native Kotlin Android application on a commercially available Temi robot running Android 11 (SDK 30)~\cite{temi2026}.
We customized the robot's facial appearance with a human-inspired design. 
Both the conversational and classification LLM used were served over two A40 GPUs each using the vLLM paged attention python library \cite{kwon2023efficient}.
The robot's physical embodiment was designed to support user engagement throughout the conversation. Detailed system-performance measurements are reported in Appendix~\ref{app:perf}. The following sections describe the system architecture and response-generation process,
also summarized in Fig.~\ref{fig:Framework}:

\paragraph{Mic and Audio Capture}
At each conversational turn $t$, ReMI's built-in microphone captures the participant's spoken utterance $a_t$ as a speech signal $s_t$.

\paragraph{Speech Recognition}
The captured audio is transcribed using Whisper Large V3 Turbo \cite{radford2022whisper}, producing the textual
utterance
\begin{equation}
\label{eq:asr}
s_t = \mathrm{Mic}(a_t),
\qquad
x_t = \mathrm{ASR}(s_t),
\end{equation}
where $s_t$ denotes the recorded speech at turn $t$ and $x_t$ its
transcription. The transcript is then passed to the dialogue manager. Automatic Speech Recognition runs on the bridge laptop rather than on the robot or the cluster, and takes well under a second for a typical turn.

\begin{figure}
    \centering
    \includegraphics[width=1.0\linewidth]{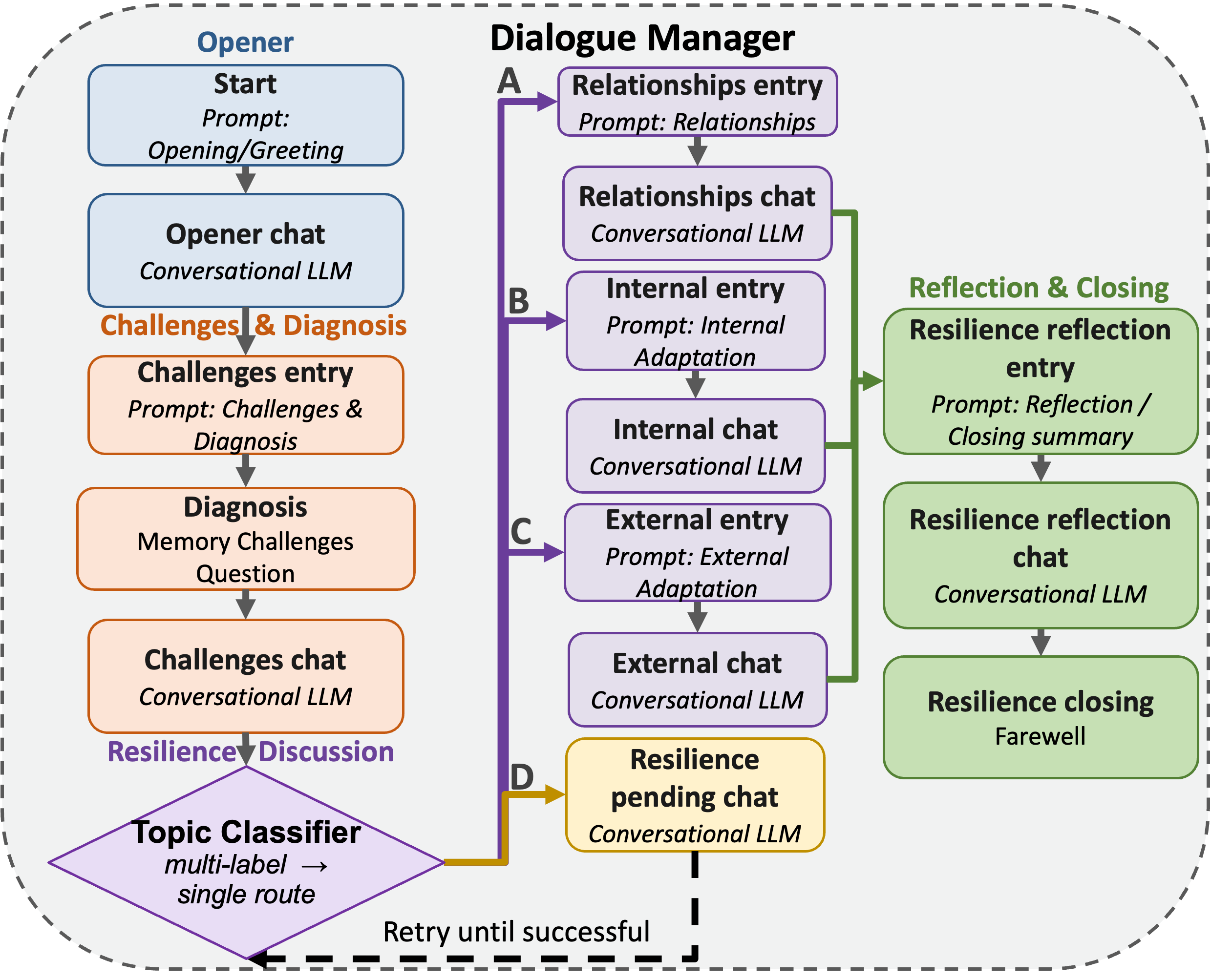}
    \caption{The \textbf{Dialogue Manager} dialogue phases, described in Sec.~\ref{dialoguemanager}, coordinates the conversation flow and selects the appropriate system response.}
    \Description{Flowchart of ReMI's dialogue manager. The interaction begins with an opener
from 0--7 minutes, followed by a challenges and diagnosis phase from 7--15
minutes, and a resilience discussion from 15--30 minutes. After the challenges
chat, a multi-label topic classifier routes the conversation into one or more
of four paths: relationship, internal adaptation, external adaptation, or a
resilience-pending path for content not yet related to the three resilience
topics. The relationship, internal, and external paths each begin with a
topic-specific prompt and continue with a conversational language model.
The resilience-pending path retries classification until a relevant topic is
identified. The topic-specific conversations then transition to a reflection
and closing phase, where the system provides a resilience reflection,
conversational closing summary, and farewell.}
    \label{fig:conversation}
\end{figure}

\paragraph{Dialogue Manager}\label{dialoguemanager}
The dialogue manager has four phases (Fig.~\ref{fig:conversation}), inspired by the feedback from the Prototype stage (Table~\ref{table:timeline}):

\textbf{1. Opener phase} (7 min): ReMI begins with a predefined greeting and a set of opening questions, while using the conversational LLM to respond to and build on the participant's answers. This phase is intended to establish rapport and create a comfortable conversational environment for disclosing personal information.

\textbf{2. Challenges \& Diagnosis phase} (8 min): ReMI asks about the participant's experiences with memory changes and the challenges they have encountered. The conversational LLM generates context-aware responses grounded in what the participant has shared.

\textbf{3. Resilience Discussion phase}\label{definitions} (15 min): ReMI uses a \textbf{Topic Classifier} to identify resilience-related cues from the preceding conversation and select a corresponding reflection pathway. The reflection pathways were informed by 10 dementia-care experts, who reviewed statements from public YouTube interviews with people living with dementia, identified resilience-related content, explained their reasoning, and suggested how the robot could respond during the Empathize and Define stages (Table~\ref{table:timeline}). Thematic analysis of these annotations identified three resilience dimensions and corresponding strategies: A) \textbf{Relationship resilience}, covering social connection and supportive relationships, which ReMI explores by prompting reflection on how others support resilience; B) \textbf{Internal adaptation}, covering psychological adjustment, acceptance, and emotional coping, which ReMI explores by asking what has helped participants adapt and move forward; and C) \textbf{External adaptation}, covering meaningful activities, routines, and support-seeking, which ReMI explores by asking how these behaviors help participants adapt and maintain what matters to them. When no resilience cue is detected, ReMI uses open-ended follow-up questions until one emerges. The identified dimension then determines ReMI's reflective strategy.

Computationally, when ReMI enters the resilience-discussion phase, the topic classifier estimates

\begin{equation}
u^{z}_{t} = \left[\,z_{\text{pre}},\; H_{t-1},\; x_t\,\right],
\qquad
\hat{z}_{t,k} = \mathbb{I}\left[\textsc{Parse}_k\!\left(C_\theta(u^{z}_{t})\right) = \texttt{Yes}\right],
\end{equation}

where $x_t$ denote the participant's transcribed utterance at conversational turn
$t$ and $H_{t-1}$ the preceding conversation history. $z_{\text{pre}}$ is a fixed five-shot prompt that instructs the model to produce
supporting clues, a
short 
reasoning chain, and then a \texttt{Yes}/\texttt{No} decision
for each category; $C_\theta$ denotes the fine-tuned LLM, decoded greedily; and
$\textsc{Parse}_k$ extracts the decision for category
$k \in \{\textrm{Relationships}, \textrm{Internal}, \textrm{External}\}$ from the 
\textsc{classification} line,
and returns \texttt{Nothing Related} if none is found (Appendix~\ref{app:classifier_prompt}) \cite{sun2023text}. When multiple resilience topics are detected, ReMI samples a single topic uniformly to foster deep engagement without causing cognitive overload.
Because the classifier re-reads the accumulated transcript up to the end of challenges \& diagnosis, it is
the slowest interaction-path call, a median of 48\,s per call in deployment,
against 3\,s for a conversational reply,
and we
therefore use n-gram speculative decoding with 100 speculative tokens per step to speed up the classifier. As speculative decoding is exact~\cite{leviathan2023fast}, it reduces latency without changing the output distribution.

We fine-tuned Qwen3-\allowbreak VL-\allowbreak 32B-\allowbreak Instruct~\cite{yang2025qwen3} as a four-category multi-label classifier using QLoRA~\cite{dettmers2023qlora} (rank 8, $\alpha{=}16$,
dropout 0.05, applied to the attention projections). 
The model was trained for 4 epochs with AdamW at a peak learning rate of $2\times10^{-4}$ under a cosine
schedule with 10\% warmup, using an effective batch size of 32 (per-device
batch size 1, gradient accumulation 4, 8 A40 GPUs). 
Training used the 77 expert-annotated YouTube statements.
The model was evaluated on a stratified held-out set of 20 statements. 
It achieved a macro-averaged $F_1$
of 0.77 and Hamming accuracy of 83.75\%. Precision was 1.00 across all four
categories, while macro recall was 0.64, indicating that the classifier tended
to under-predict resilience cues.

\textbf{4. Reflection \& Closing phase} (2-3 min): the conversation history is used to generate a summary and a personalized resilience-oriented reflection. This reflection highlights coping strategies, personal growth, and adaptive behaviors expressed during the conversation before ReMI concludes with a closing script. 

To support conversational \textit{coherence} and \textit{tone}, identified as key design needs during the Prototype stage (Table~\ref{table:timeline}), we developed a \textbf{conversational LLM}\label{convoLLM} by fine-tuning Qwen3-VL-32B-Instruct~\cite{yang2025qwen3} on resilience-oriented dialogues distilled from Gemini 2.5 Pro~\cite{comanici2025gemini}.  We distilled from Gemini 2.5 Pro as pilot testing indicated that the base model was insufficient for sustained, reflective resilience conversations. Training used 204 simulated dialogue sessions across 20 personas, producing 15{,}299 teacher-generated turns. ReMI generates its next response according to

\begin{equation}
    r_t =
    G_{\phi}
    \left(
        x_t,\,
        H_{t-1},\,
        d_t
    \right),
    \label{eq:response_generation}
\end{equation}

where $G_{\phi}$ is the conversational language model and $d_t$ represents the
current dialogue phase. After each exchange, the conversation history is
updated allowing ReMI to remain grounded in the participant's prior responses and
autonomously adapt its follow-up questions as the conversation progresses. We deployed the resulting model on the university's protected computing infrastructure rather than an externally hosted LLM service to protect participants' sensitive conversational data (see Appendices~\ref{app:llm_training} and~\ref{app:prompt} for training details and system prompts).

\paragraph{Robot Motion and Facial Expressions}\label{motionandfacial}
The trained language model operated within a broader multimodal communication framework, identified in Ideate phase (Table~\ref{table:timeline}). During conversations, the robot displayed contextually appropriate facial expressions (e.g.,  gentle smile, concerned, or neutral) selected by the conversational framework to match the affective tone of its responses, following the expressive behavior design \cite{antony2025xpress} (Appendix~\ref{app:faces}). To improve accessibility for older adults, spoken responses were accompanied by subtitles, providing multimodal communication support \cite{tanaka2017detecting}. To indicate ReMI was listening, during participant speech the robot raised its
head to 20° above horizontal and nodded by lowering it 15° every 2.5\,s,
returning after 0.5\,s (approximately 24 nods/min). Nodding stopped when speech capture ended.

\section{Studies}\label{studyoverview}
We employed two evaluation methods: \textbf{(1) The Evaluation of System Components with Simulated Users (Section~\ref{systemevaluation})}, using simulated users to compare structured and monolithic approaches and their variations at scale under controlled conditions, while reducing the time, cost, and privacy constraints of evaluations with people living with cognitive impairment~\cite{zhang2025bootstrapping};
\textbf{(2) Pilot Full System Evaluation with Individuals
Living with Cognitive Decline (Section~\ref{humanstudy})}, approved by the University IRB, 
to examine how resilience-oriented conversations unfold when the integrated system interacts with people living with cognitive decline.

\subsection{Evaluation of System Components with Simulated Users
}\label{systemevaluation}
\subsubsection{Method}
To evaluate the effectiveness of our designed conversational framework, we compared it with a generic conversational baseline. The evaluation involved three preparation steps followed by a final rating step, described below.

\textit{Generating 40 Personas.} Individuals living with cognitive impairment exhibit diverse communication styles, backgrounds, and symptoms. To represent this diversity, we randomly selected 40 participants from our YouTube dataset, which contains transcripts from publicly available videos of people living with dementia sharing their experiences online, with each participant based on a real individual. The university IRB determined that this secondary research using publicly available data did not require informed consent.
For each participant, we generated a simulated user persona based on the participant's recorded conversations.
Our team's domain expert, a physical therapist with extensive dementia experience across clinical, educational, advocacy, community, and care-partner roles, reviewed several initial personas. They provided qualitative feedback on the plausibility of their communication styles and conversational behaviors, including avoiding overly tragic or dramatized narratives in the initial conversations. This feedback informed the generation of the remaining personas. Each persona described the individual's adversity context, social relationships, and internal and external adaptations, incorporating direct quotes from the original conversations. Twenty of these personas were also used to distill the conversational model (Appendix~\ref{app:llm_training}); the remaining twenty were added to increase statistical power. The persona conditions only the simulated user, which is acted by Gemini 2.5 Pro. The conversational LLM was never given the persona description, at training or at evaluation, and generated each reply from the current utterance, the dialogue history, and the current dialogue phase alone (Eq.~\ref{eq:response_generation}). Any familiarity gained during distillation would in any case affect both conditions equally, since they share a model and are compared within persona.

\textit{Creating conversations for both conditions for each persona.}
For each persona, we generated four conversations—two per condition—to capture variability across repeated generations while holding the persona and simulated-user implementation constant. Each conversation was generated by a simulated user following the BASIS prompting framework~\cite{zhang2025bootstrapping}: a static prompt specified role and format, while an interaction prompt was rebuilt each turn from the persona and dialogue history. 

Both conditions used the same Qwen model and conversational goals, where conversations began with rapport-building before addressing challenges, diagnosis, or one of three resilience-based adaptation strategies. The conditions differed in instruction delivery, topic selection, and pacing (Table~\ref{tab:prompting_conditions}). Specifically, the monolithic condition received the instructions as a single end-to-end prompt, whereas the structured condition followed our conversational framework (Fig.~\ref{fig:Framework}; prompt details in Appendix~\ref{app:prompt}). For pacing, we averaged the amount of turns per phase from three 30 minute test conversations performed by the authors: 9 robot turns for rapport, 9 for challenges and diagnosis, 17 for resilience discussion, followed by reflection and closing. Structured conversations followed these phase targets (73--77 total turns). Monolithic conversations controlled their own pacing but did not self-terminate in pilot testing, so they were capped at 73 turns. 

\begin{table}[t]
\centering 
\caption{Monolithic vs.\ structured prompting.}
\footnotesize
\setlength{\tabcolsep}{3pt}
\begin{tabularx}{\columnwidth}{@{}p{1.5cm} >{\raggedright\arraybackslash}X >{\raggedright\arraybackslash}X@{}}
\toprule
 & \textbf{Monolithic} & \textbf{Structured (Figure \ref{fig:conversation})} \\
\midrule
Delivery & Entire instruction set given once at session start; unstructured, end-to-end prompting &
Phase-specific prompt swapped in at each phase \\
Topic choice & Model decides turn by turn from the entire instruction &
Classifier selects the reflection pathway from conversation history \\
Pacing &
Model determines transitions; capped at 73 total turns &
Phase-specific turn targets; 73--77 total turns \\
\midrule
\multicolumn{3}{@{}p{\columnwidth}@{}}{\textit{Both conditions use identical
instruction text; only its delivery differs.}} \\
\bottomrule
\end{tabularx}
\label{tab:prompting_conditions}
\end{table}

\textit{A conversational quality rubric.}
To evaluate the two prompting conditions we created a rubric with the domain
expert in our team, with each criterion scored on a 1--5 Likert scale.
These three criteria include: 
\textbf{1. Conversational coherence}: determines whether the robot remained grounded in the user's previous utterance, followed the user's lead, and asked relevant follow-up questions;
\textbf{2. Tone}: determines whether the robot acknowledged the user's emotions, used open-ended questions tied to the conversation, and encouraged reflection; and
\textbf{3. Timing}: determines whether the robot introduced resilience reflection at an optimal point in dialogue, paced interactions to explore topics deeply, transitioned smoothly from casual rapport-building to personal challenges and adaptation, and followed the user's direction rather than forcing a return to resilience (rubric details in Appendix~\ref{app:rubric}).

\textit{Human Ratings.} 
Two authors, blinded to study condition, manually graded the simulated conversations using the rubric designed with the domain expert. This first involved establishing that the two raters agreed on how to grade the conversations. Therefore, both raters graded 20\% of the conversations and then the inter-rater agreement was measured using Cohen's k quadratic-weighted. This resulted in a Cohen's k quadratic-weighted score of 0.776 representing substantial agreement between the raters~\cite{landis1977measurement}. 
Overall, 32 conversations were rated by two raters and the remaining 128 conversations
were then divided evenly between the two raters, so that each of those
conversations was scored by a single rater.



 
\textit{Analysis.}
We averaged the two conversations per condition for each persona ($n=40$) and compared conditions using paired $t$-tests, reporting mean differences, 95\% CIs, and Cohen's $d_z$. Wilcoxon signed-rank tests provided a robustness check. We assessed length effects using matched-length comparisons and correlations between conversation length and overall ratings.

\subsubsection{Results}\label{labresults}

As shown in Table~\ref{tab:study1results}, the structured condition had a higher overall score than the monolithic condition ($M=4.27$ vs.\ $3.88$; $\Delta=+0.40$, 95\% CI $[+0.28,+0.51]$; $t(39)=7.11$, $p<.001$, $d_z=1.12$). This difference was primarily driven by Timing ($\Delta=+1.34$, $t(39)=9.54$, $p<.001$, $d_z=1.51$), reflecting more gradual progression from rapport building to challenges and resilience. Coherence was near ceiling in both conditions (4.97 vs.\ 4.99), while the Tone comparison was inconclusive ($\Delta=-0.14$; $p=.056$ parametric, $p=.045$ Wilcoxon). We therefore interpret the simulation as evidence that explicit dialogue orchestration shapes conversation-level pacing and trajectory, instead of generally improving individual-response quality (see Appendix~\ref{app:example} for a side-by-side comparison of a monolithic and structured conversation).

\rev{Two factors may explain why the framework improved timing but not response quality. First, the dialogue manager controls conversational progression, while both conditions share the same instructions and goals. Second, coherence and tone are evaluated at the response level, whereas timing is assessed across the session. Notably, both conditions received positive ratings for coherence and tone.}

      \begin{table}[t]
      \centering
      \caption{Conversational quality of structured versus monolithic prompting on the resilience-focused rubric.}
      \label{tab:study1results}
      \small
      \resizebox{\columnwidth}{!}{%
      \begin{tabular}{@{}lcccccc@{}}
          \toprule
          Dimension & Structured & Monolithic & $\Delta$ & $t(39)$ & $d_z$ & S/T/M \\
                    & $M$ (SD)   & $M$ (SD)   &          &         &       &       \\
          \midrule
          Coherence & 4.97 (0.16) & 4.99 (0.08) & $-0.01$ & $-0.44$      & $-0.07$ & 1/38/1 \\
          Tone      & 3.21 (0.36) & 3.34 (0.38) & $-0.14$ & $-1.97$      & $-0.31$ & 8/16/16 \\
          Timing    & 4.64 (0.46) & 3.30 (0.77) & $+1.34$ & $9.54^{***}$ & $1.51$  & 35/4/1 \\
          \midrule
          \textbf{Overall} & \textbf{4.27 (0.22)} & \textbf{3.88 (0.30)}
              & $\mathbf{+0.40}$ & $\mathbf{7.11^{***}}$ & $\mathbf{1.12}$
              & \textbf{35/1/4} \\
          \bottomrule
      \end{tabular}%
      }
\\[2pt]\footnotesize
Persona-level averages ($n=40$). $\Delta$ = structured $-$ monolithic;
$d_z$ = paired effect size; S/T/M = structured higher/tied/lower.
$^{***}p<.001$; two-tailed.
Coherence was at ceiling; Tone was inconclusive ($p=.056$; Wilcoxon $p=.045$).
  \end{table}
  
The structured framework's quality advantage was not explained by conversation length. Restricting the analysis to the 25 structured conversations with the same 73-turn length as the monolithic condition produced a similar advantage ($+0.36$, $t = 4.36$, $p < 0.001$). Longer structured conversations also did not receive higher ratings ($+0.05$, $t = 0.63$, n.s.), and conversation length was not correlated with overall quality in either condition (structured $r = +0.05$; monolithic $r = -0.24$).

\subsection{Pilot Full System Evaluation with Individuals Living with Cognitive Decline}\label{humanstudy}


Following the system component evaluation, in which the structured approach showed better timing, we further implemented the structured system and conducted a feasibility study of the full system with seven lab participants and three in-home participants. The laboratory study examined ReMI's ability to facilitate resilience-related conversations in a controlled environment, whereas the in-home study examined how these conversations unfolded in more natural contexts. We present the in-home sessions as case studies to enable a deeper examination of how ReMI interacted with participants' unique life experiences, backgrounds, and everyday contexts. This approach is consistent with HCI and HRI research that use carefully selected cases to investigate complex interactions and generate design knowledge rather than population-level estimates~\cite{dix2010human,cuadra2026privacy}, including prior case studies involving older adults~\cite{leung2022exploring}, children~\cite{coninx2016towards}, and specialized teams~\cite{shank2026warrior}. 
All 10 deployment sessions ran autonomously without researcher intervention; detailed latency, retry, and reliability measurements are reported in Appendix~\ref{app:perf}. \rev{Two researchers monitored each session and could intervene if a participant showed signs of distress; no distress was observed during the one-hour sessions.}
Participant demographics are presented in Table~\ref{tab:participant-demographics}, with in-home participants identified using pseudonyms. \rev{Time since diagnosis was not systematically collected under our IRB protocol but was volunteered by some in-home participants during extended engagement; we report it in the case studies where available.}


\renewcommand{\arraystretch}{1}

\renewcommand{\arraystretch}{0.85}
\setlength{\tabcolsep}{3pt}

\begin{table}[t]
\caption{Participant Demographics and Study Context}
\label{tab:participant-demographics}
\centering

\small
\begin{tabular}{
c
c
c
c
c
l
}
\toprule

\textbf{ID} &
\textbf{Age} &
\textbf{Gender} &
\textbf{Context} &
\textbf{Diagnosis} &
\textbf{BRS} \\

\midrule

1 & 72 & M & In-lab & MCI & 5.0 \\
2 & 77 & M & In-lab & MCI & 3.3 \\
3 & 68 & M & In-lab & MCI & 3.6 \\
4 & 85 & M & In-lab & Dementia & 3.5 \\
5 & 78 & M & In-lab & MCI & 3.7 \\
6 & 83 & M & In-lab & Vascular dementia & 3.7 \\
7 & 81 & F & In-lab & Dementia/AD & 3.7 \\
Esther & 77 & F & In-home & MCI & 4.7 \\
Ben & 70 & M & In-home & bvFTD & 2.3 \\
Leah & 83 & F & In-home & Dementia & 3.3 \\

\bottomrule
\end{tabular}

\vspace{1mm}

\begin{minipage}{0.9\linewidth}
\footnotesize
\textit{Note.} BRS = Brief Resilience Scale (1 = low resilience; 5 = high resilience); MCI = mild cognitive impairment; AD = Alzheimer's disease; bvFTD = behavioral variant frontotemporal dementia.
\end{minipage}

\end{table}
\textit{Measures.} In both human user studies, the participants filled out the Brief Resilience Scale (BRS) \cite{smith2008brief} prior to the study. The BRS measures an individual's perceived ability to recover from stress and adversity and has been shown to be reliable for use with clinical populations, including patients with chronic health conditions \cite{kuzu2025real,zietse2025daily}. It provided baseline resilience context, helping interpret participants’ reflections without assessing post-interaction change, as ReMI's goal was to recognize and articulate existing resilience resources.
Following the interaction, participants completed the System Usability Scale (SUS) \cite{brooke1996sus} to assess the perceived usability and participated in a semi-structured interview to explore their experiences with the ReMI system.

\renewcommand{\arraystretch}{0.85}
\setlength{\tabcolsep}{3pt}
















\begin{table}[t]
\caption{Resilience-Related Conversation Characteristics for In-Lab Participants}
\label{tab:inlab-results}
\centering
\scriptsize
\setlength{\tabcolsep}{2.5pt}

\begin{tabular}{cccp{3.0cm}cccccc}
\toprule
\textbf{ID} &
\rev{\textbf{Dx}} &
\textbf{\#} &
\textbf{Resilience Topics} &
\textbf{Rel.} &
\textbf{Int.} &
\textbf{Ext.} &
\textbf{Total} &
\textbf{Depth} &
\textbf{SUS} \\
\midrule
\textbf{1} & \rev{MCI} & 5 & Gardening; friendships; self-centering; parenting; future planning
& 16 & 5 & 11 & 32 & 2.2 &  62.5 \\

\textbf{2} & \rev{MCI} & 6 & Family and friendships; loss; daughter; politics; emotional restraint; greater acceptance of others
& 21 & 12 & 8 & 41 & 2.2 &  62.5 \\

\textbf{3} & \rev{MCI} & 3 & Research; board service; learning with spouse
& 5 & 0 & 37 & 42 & 2.7 &  75.0 \\

\textbf{4} & \rev{Dem.} & 5 & Outdoors; electric cars; upbringing; friendships
& 7 & 5 & 33 & 45 & 2.2 &  70.0 \\

\textbf{5} & \rev{MCI} & 2 & Gratitude; spouse appreciation
& 4 & 55 & 0 & 59 & 2.1 &  59.0 \\

\textbf{6} & \rev{Dem.} & 4 & Shopping; spouse activities; memory cafés; films
& 4 & 0 & 22 & 26 & 1.6 & 45.0 \\

\textbf{7} & \rev{Dem.} & 4 & Music; note-taking; memory reconstruction; seeking help
& 3 & 3 & 35 & 41 & 2.3 &  57.5 \\
\bottomrule
\end{tabular}

\vspace{1mm}

\begin{minipage}{0.9\linewidth}
\footnotesize
\textit{Note.} \# = number of distinct resilience topics identified; related content discussed within the same incident was grouped as one topic.
Rel., Int., and Ext. = percentage of conversational turns coded for relational,
internal, and external adaptation, respectively.
Total = percentage of turns containing any resilience-related content; categories may overlap.
Depth = mean depth of resilience-related content (1--3).
\rev{Dx = reported diagnosis; Dem. = dementia (including vascular dementia and Alzheimer's disease).}
SUS = System Usability Scale (0--100)\rev{; 68 is the commonly used benchmark for average usability \cite{lewis2018item}}.
\end{minipage}

\end{table}

\textit{Analysis.} For the first seven participants, we first identified and quantified instances in which participants discussed resilience-related experiences. These instances were coded into three categories: \textit{relationship resilience}, \textit{internal adaptation}, and \textit{external adaptation}, as described in Sec.~\ref{definitions}.
We then calculated the proportion of conversational turns associated with each of the three resilience dimensions. We also characterized the depth of resilience exposure for each participant using a three-level ordinal coding scheme: (1) general resilience-related statements, (2) personally grounded resilience-related content, and (3) deeper reflective disclosure involving feelings, personal meaning, identity, values, or self-understanding. One researcher coded all resilience-related conversational turns using the predefined resilience categories and depth scheme. \rev{After training on a separate transcript, a second coder independently coded four transcripts (174 of 436 exchanges; 40\%). We selected 40\% to ensure that at least 28 cases of each resilience dimension were represented in the agreement sample \cite{sim2005kappa}. Overall agreement across the three resilience dimensions was 90.8\% ($\kappa = .71$).} Finally, we conducted thematic analysis of the post-interaction interviews to identify broader themes in participants' experiences with ReMI.
For the home case studies, we conducted a case-based qualitative analysis to examine how ReMI’s structured embodied conversational mechanisms operated within each participant’s lived context. Guided by the three forms of resilience, we identified resilience-relevant moments and examined the participant's initial resilience cues, the pathway selected by the system, how the robot grounded its response, and how the participant responded. We also examined participants’ reflections on their experiences with the robot. 



\subsubsection{Laboratory Study Results}\label{labstudy}

Across the seven participants, who ranged in age from 68 to 85 and had diagnoses ranging from MCI to dementia, conversations with ReMI elicited diverse resilience-related discussion. 
Participants discussed between two and six distinct resilience topics across conversations, ranging from brief mentions to more extended reflections.
Relational adaptation accounted for approximately 3--21\% of participant turns, internal adaptation for 0--55\%, and external adaptation for 0--37\%. This variation illustrates differences across participants in the experiences, relationships, coping strategies, and sources of meaning emphasized during the conversations. Overall, resilience-related topics accounted for approximately 26--59\% of participants’ conversational turns, consistent with the conversation structure: interactions began with rapport-building and general discussion before transitioning to resilience-oriented reflection on relationships and adaptations.

\rev{Resilience patterns also differed descriptively by participants' reported cognitive impairment status (Table~\ref{tab:inlab-results}). Among lab participants with dementia, a greater proportion of conversational turns were coded as external adaptation (mean 30\%) than relational (5\%) or internal adaptation (3\%). For participants with MCI, the proportions were more balanced (14\%, 12\%, and 18\%, respectively). ReMI detected all three resilience cue types in both groups (four valid sessions per group, excluding two with system errors). Importantly, ReMI aims to recognize resilience across cognitive conditions rather than distinguish between them. We therefore applied the same framework to participants with MCI and dementia, without designing the study for group comparisons. Given the small sample and lack of group-specific ground-truth annotations, these descriptive observations cannot establish differences in resilience expression or classifier performance.}

Participants also reflected positively on the robot's role in facilitating these conversations. P2 noted that although the robot asked a number of questions, ``\textit{They weren't bothersome... the type of questions that it was asking},'' suggesting that the prompts supported continued conversation without feeling intrusive. For P4, whose care partner was present during the interview, ReMI's grounding was also apparent to her: ``\textit{It was clear that she’s (the robot) mirroring, it was beautiful}.'' She also felt that the interaction created a different space for disclosure, observing that ``\textit{He doesn't speak that openly with humans}.'' She emphasized the value of having a private space where a person could talk to a robot or device and ``\textit{share anything they want}.'' Similarly, P5 described the robot as easier to speak with because ``\textit{there's no judgment}.'' Participants also appreciated moments when the robot appeared to connect with their interests and ways of communicating. P4 described the robot as ``\textit{speaking my language},'' particularly during discussions of self-driving cars as a way to support safe driving with cognitive decline. 
This suggests that ReMI's grounded responses aligned with the participant's interests and supported personally meaningful reflection. Participants also noticed ReMI's embodied social cues, with P2 specifically describing ``\textit{like the blinking, the sparkles}'', suggesting that simple facial behaviors contributed to the perceived social character of the interaction.

Despite this, participants’ conversation-depth scores ranged from 1.6 to 2.7 on a 1--3 scale, with three participants scoring 2.2 (Table \ref{tab:inlab-results}). 
SUS scores ranged from 45.0 to 75.0 across the seven in-lab participants (\(M=61.6\)), indicating variability in perceived system usability. \rev{For context, a SUS score of 68 is commonly used as the benchmark for average usability \cite{lewis2018item}.} 
This suggests that conversations remained largely descriptive, focusing on experiences, circumstances, actions, relationships, and other contextual details.
Participants also identified opportunities to improve the robot's nonverbal behavior, especially that ``\textit{the head nodding is interrupting} (P5).'' This suggests that nonverbal behaviors should be carefully timed and calibrated
to avoid introducing unnecessary distraction, particularly given the attentional
and cognitive challenges that can accompany cognitive impairment.

\subsubsection{In-home Study Results}\label{homestudy}

Participants engaged with the robot’s resilience-oriented prompts in different ways, shaped by their distinct pathways to resilience. The supplementary video provides examples of these conversations and the resilience topics discussed.



\paragraph{Case Study 1: Maintaining Independence Following a Recent MCI Diagnosis}

Esther was a 77-year-old woman who had received an MCI diagnosis three weeks before the study. She lived independently and reported high baseline resilience (BRS = 4.7/5). A clock in her living room displayed the phrase ``\textit{one day at a time},'' which she described as a personal motto. Because her diagnosis was only three weeks old, we considered her an especially informative case for examining resilience-reflective dialogue during the early period of adjustment to MCI.

Although the diagnosis was recent, Esther's family history of cognitive impairment had made the possibility somewhat expected.
After several exchanges about the weather to build rapport, ReMI asked, ``\textit{Would you be open to sharing when you first noticed any changes related to your memory or thinking?}'' Esther described approaching her diagnosis by explaining, ``\textit{It's just reality and [I've] learned to live with it}.'' She also emphasized the importance of maintaining her independence: ``\textit{I can still be in control of what I do and say and...live a normal life so far}.''

After Esther described her interpretation of the diagnosis, the robot selected the \textbf{external adaptation} pathway to explore how she maintained independence and engagement despite cognitive changes. 
Her statement to the robot, ``\textit{In spite of my shortcomings with memory, I still can do things,}'' reflects a shift from acknowledging memory difficulties to recognizing retained abilities.

Esther’s case illustrates how ReMI helped structure personally meaningful experiences around different dimensions of resilience, allowing deeper reflection beyond brief exchanges. 
Esther described her interaction with the robot as ``\textit{pretty honest}.'' Although ReMI had begun with casual topics such as the weather, she contrasted the interaction with typical conversations with strangers, which might start similarly but ``\textit{don't get into real serious discussion}.'' Esther reported high perceived usability (SUS = 100), expressed interest in future studies, and suggested that subtitles remain on screen longer to support cognitive processing: ``\textit{keep it on the screen a little longer}.''


\paragraph{Case Study 2: The Advocate with Dementia}

Ben was a 70-year-old man diagnosed with behavioral variant frontotemporal dementia (bvFTD) six years earlier, and a low baseline resilience (BRS = 2.3/5). He lived with his spouse and was an active dementia advocate, leading support groups, volunteering with nonprofit organizations, and speaking publicly about dementia. Because his advocacy work offered a unique perspective on long-term adaptation and identity following diagnosis, we specifically recruited Ben for the home case study.

Ben's case illustrates how resilience-reflective dialogue can follow resilience cues embedded within a participant's narrative while also revealing the value of structured guidance in uncovering less foregrounded aspects of adaptation. Although Ben initially framed his post-diagnosis adaptation through advocacy, purpose, and helping others (“\textit{After I got diagnosed, I knew I could do one of two things: I could sit in a chair in a corner the rest of my life and be pitiful, or I could do what I've always done and try to make a difference in others' lives.}”), the conversation later surfaced relationship resilience when he identified his care partner as a central source of support. When asked what had helped him most, Ben responded, “\textit{Probably knowing that my care partner was there with me.}” The system recognized this relationship-resilience cue and selected the \textbf{relationship} reflection pathway, shifting the conversation from his broader advocacy identity toward exploring how interpersonal support shaped his adaptation to dementia. Ben explained: 
``\textit{When I finally got my diagnosis, she immersed herself in literature and taught herself a lot of things about my dementia and dementia in general...I just think that I can rely on her and, knowing the type of person that she is, I know that she will keep her word. So I don't have any fear about the future.}”
This exchange illustrates how structured resilience guidance can shift reflection beyond an initially salient source of strength and identity, such as advocacy, toward other meaningful dimensions of adaptation, such as supportive relationships.

While reflecting, although Ben felt that the robot ``\textit{really seemed to
grasp the meaning and the essence of my replies,}'' he described the interaction
as ``\textit{diving wide, not deep}.'' His SUS score was 55, toward the lower end
of the 45.0--75.0 range observed among the in-lab participants. Within the scope of this study, where the goal was to examine whether the system could support resilience-oriented reflection, ReMI identified meaningful resilience themes and facilitated discussion across multiple aspects of his experience. However, deeper exploration of these themes may require longitudinal interactions that allow the robot to revisit previously discussed experiences and dive deeper.

\paragraph{Case Study 3: The Long-Term Adapter with Dementia}

Leah was an 83-year-old woman living with dementia and her spouse, with medium resilience scores (BRS=3.33/5). Her longer-term experience adapting to dementia provided an opportunity to examine how the robot supported reflection on established coping strategies, relationships, and identity. The interaction took place in her home, where her dog moved in and out of the conversation and eventually fell asleep on her lap, contributing to the calm and familiar atmosphere of the home-based interaction.

After a few exchanges about the weather, ReMI asked about her diagnosis. Leah described becoming more open about it in interactions with others, explaining: ``\textit{What helped me most was honesty and trust of those I was speaking to...it was the relationship of friendliness and acceptance that I was benefiting from}.'' Her responses also reflected internal adaptation, particularly in managing others' negative reactions while maintaining self-confidence.

Building on these cues, the robot selected the \textbf{internal adaptation} pathway to explore how Leah’s experiences shaped her understanding of herself. The robot asked, ``\textit{What have you learned about yourself through this experience of being so honest?}'' Leah then shifted the conversation toward her husband’s role in her adaptation, describing him as ``\textit{very, very supportive}'' and explaining that his encouragement helped her ``\textit{keep not giving up.}'' When the robot asked what she might share with someone experiencing a similar situation, Leah further articulated an internal perspective on resilience, emphasizing the importance of maintaining her sense of self despite others’ reactions: ``\textit{You are the best you can be, and if somebody's not able to see that and appreciate who you are and what you can do...it's not the you, it's the them.}'' This quote illustrates how relationship experiences serve as an entry point for
deeper reflection on her internal adaptation.

Reflecting afterward, Leah noted that the question about her husband ``\textit{was a little bit different path}'' because she typically considered these experiences ``\textit{in my terms}'' rather than from the perspective of her husband’s support. She explained that the question ``\textit{hit my brain for a moment},'' 
suggesting that the robot prompted her to consider an additional dimension of her adaptation that she had not previously foregrounded. Her SUS score was 72.5. Thus, for a participant like Leah with longer-term experience adapting to dementia, the robot functioned as a facilitator for reconsidering familiar experiences from a relational perspective.


Overall, the three cases show ReMI operated across participants with different diagnoses and adaptation histories, surfacing different resilience themes and interaction needs.



\section{System Design Implications and Limitations}
In this work, we proposed ReMI as a framework for resilience-oriented human--robot interaction within a single session. ReMI was developed around several system design considerations for resilience-oriented robots.
First, \textbf{resilience-oriented dialogue should account for multiple, context-specific forms of resilience: relational resilience, internal adaptation, and external adaptation}. In ReMI, these dimensions provide practical categories for recognizing resilience-related cues and selecting corresponding reflection pathways.
Second, \textbf{sensitive long-form dialogue should include explicit conversation-level orchestration in addition to flexible turn-level generation.} Our simulation results suggest that its primary benefit is not improving the wording or coherence of individual responses, but controlling when sensitive topics are introduced and how the interaction progresses across conversational phases. Deployment also exposed a practical cost of whole-history routing: topic classification was slower than conversational generation because each routing decision reprocessed the accumulated transcript (Sec.~\ref{dialoguemanager}).
Third, \textbf{reflections should be coherent, appropriately timed, and delivered in a reflective rather than assertive tone}. Reflection need not follow every resilience-related cue; systems should consider the conversational context and whether sufficient information has been established.
These three design guidelines enabled participants living with cognitive decline in the human studies to discuss resilience-related topics related to their diagnosis.
 
The case studies showed a “diving wide, not deep” pattern, consistent with the laboratory results in which conversations remained largely descriptive, instead of focusing on feelings or deeper interpretations. As such, beyond resilience-specific system design, we recommend that \textbf{conversational depth may need to develop across repeated interactions rather than within a single session}. A single interaction may be better suited to mapping a person’s broader resilience landscape and identifying themes for future reflection. Longitudinal systems could revisit these experiences and build richer conversational context over time.

Finally, \textbf{embodied social behaviors should balance expressiveness with cognitive load}. Participants living with cognitive impairment noticed and sometimes positively responded to ReMI's facial behaviors, suggesting that even simple embodied cues can contribute to the social character of the interaction. On-screen subtitles additionally supported accessibility during the conversation, though participants suggested that they could remain visible longer while they formulated their responses. However, repetitive nodding was also experienced as distracting. Instead of applying nonverbal behaviors continuously, conversational robots for people living with cognitive impairment should adapt their frequency and timing to the interaction context.




Our findings should be interpreted within several limitations. First, the home and lab deployment involved a small number of cases selected to provide in-depth insight rather than population-level generalization \cite{lazar2017research}. Furthermore, participants represented individuals who were already demonstrating resilience through continued engagement in meaningful activities, such as participating in research.
While these participants provided valuable insights into how resilience can be articulated and reflected upon through conversation, future work should examine how resilience-oriented systems perform with individuals experiencing greater challenges in adaptation or reduced access to supportive resources. Such studies could reveal whether conversational mechanisms developed from highly resilient participants can also support the recognition and cultivation of resilience in more vulnerable populations. 
Second, the topic classifier achieved high precision but lower recall (macro recall = 0.64), indicating that it sometimes failed to detect resilience-related cues. Consequently, some opportunities for reflection may have been missed or delayed during interaction. Future work should improve cue detection while preserving the classifier's low false-positive rate.
\rev{Third, ReMI demonstrates the feasibility of eliciting resilience-related conversations within a single session, while deeper reflection may require repeated interactions over time. Fourth, although two researchers monitored participants and could intervene, ReMI does not autonomously detect distress; future work should recognize signs of distress and prompt breaks in the conversation when appropriate. Finally, the small sample and lack of group-specific ground-truth annotations limit comparisons between participants with MCI and dementia; we identify group-specific comparisons as future work.}

Despite these limitations, this work demonstrates a promising direction for resilience-oriented conversations with people living with cognitive impairment. Separating conversation-level orchestration from flexible turn-level generation may extend to other long-form, sensitive HRI interactions that require both structure and responsiveness. More broadly, our findings point to the potential for robots to elicit resilience reflection for individuals living with cognitive decline, creating space to recognize strengths, relationships, and ways of adapting.


\begin{acks}
This project is supported by Schmidt Sciences and partially supported by NIH/NIA grant P30AG072931. We are deeply grateful to our participants for generously sharing their time, experiences, and stories with us, and we thank Mr.~Vohra for his help with the pilot study.
\end{acks}

\balance
\bibliographystyle{ACM-Reference-Format}
\bibliography{0.sample-base}

\pagebreak

\appendix

\setcounter{figure}{0}
\setcounter{table}{0}
\setcounter{equation}{0}
\renewcommand{\thefigure}{A\arabic{figure}}
\renewcommand{\thetable}{A\arabic{table}}
\renewcommand{\theequation}{A\arabic{equation}}

\section{Conversational LLM Distillation and Training Details}
\label{app:llm_training}

We distilled from Gemini 2.5 Pro as pilot testing showed that the base model was
not effective enough off the shelf for in-depth, reflective resilience
conversations. We deployed Qwen3-VL-32B on the university's protected cloud
service, instead of an externally hosted LLM, to protect participants' personal
information. We follow sequence-level distillation by treating teacher-generated
responses as hard target sequences and optimizing student next-token
cross-entropy \cite{kim2016sequence}. The teacher and student use incompatible
tokenizers, direct tokenwise distribution matching is ill-defined, therefore, we
transferred the teacher's per-token log probabilities to student tokens as
confidence weights through character span alignment \cite{nguyen2026ctpd}.
Specifically, for each student token $i$, we computed
\begin{equation}
    w_i =
    \exp\left(
    \frac{
        \sum_j |S_i \cap T_j|\,\ell_j
    }{
        \sum_j |S_i \cap T_j|
    }
    \right),
    \label{eq:token_alignment}
\end{equation}
where $S_i$ and $T_j$ denote the character spans of student token $i$ and
teacher token $j$, respectively, and $\ell_j$ is the teacher log-probability.
Thus, overlapping teacher tokens contribute to a student token's confidence in
proportion to their character-span overlap. The resulting weights were floored
at $0.1$ to bound their dynamic range and rescaled to unit mean, yielding
normalized weights $\tilde{w}_i$. We then optimized the student model using the
confidence-weighted cross-entropy objective
\begin{equation}
    \mathcal{L}_{\mathrm{distill}}
    =
    -\frac{1}{N}
    \sum_{i=1}^{N}
    \tilde{w}_i
    \log
    p_{\phi}
    \left(
        y_i \mid y_{<i}, u
    \right),
    \label{eq:distillation}
\end{equation}
where $y_i$ denotes the $i$th student-tokenized target token, $u$ denotes the
conversation context, and $p_{\phi}$ is the student model. This approach
transfers teacher confidence across incompatible tokenizers while preserving
standard gradient dynamics and avoiding parameter-heavy vocabulary projections.
Prompt tokens were masked from the loss, and turns whose teacher tokens did not
exactly reconstruct the response text were discarded.

Training used 204 simulated dialogue sessions between ReMI and 20 personas
created from YouTube interviews with individuals living with dementia, resulting
in 15{,}299 teacher-scored turns; four personas were held out for validation.
Personas were acted out by Gemini 2.5 Pro and used the structured conversational
flow from Figure~\ref{fig:conversation}. We trained the student for 2 epochs; the
adapter rank, optimizer, schedule, batch size, precision, and sequence budget
are reported once, alongside the classifier's, in Appendix~\ref{app:impl}. The
final held-out loss was 0.384.

\section{Implementation Details}
\label{app:impl}

\subsection{Shared adapter and quantization configuration}
Both fine-tuned models adapt \textsc{Qwen3-VL-32B-Instruct} with QLoRA under an
identical configuration. The base weights are loaded in 4-bit NF4 with double
quantization and a bfloat16 compute dtype; LoRA adapters of rank 8
($\alpha{=}16$, dropout 0.05, no bias) are attached to the attention projections
\texttt{q\_proj}, \texttt{k\_proj}, \texttt{v\_proj}, and \texttt{o\_proj}.
Gradient checkpointing is enabled (non-reentrant). Optimization uses fused
\textsc{AdamW} ($\beta_1{=}0.9$, $\beta_2{=}0.999$, $\epsilon{=}10^{-8}$, weight
decay 0, gradient-norm clipping at 1.0) with a peak learning rate of
$2\times10^{-4}$, a cosine schedule, and 10\% linear warmup, in bf16 with a
per-device batch size of 1 and gradient accumulation of 4 across 8 GPUs, giving
an effective batch size of 32. Sequences are left-padded and, on overflow,
truncated from the left so the most recent context is retained. Sequence packing
is not used. Loss is computed on completion tokens only; prompt tokens are masked
with \texttt{-100}. All runs use seed 42, and each configuration was trained once.

\subsection{Conversational model distillation}
The student is trained with a maximum sequence length of 4{,}096 tokens; when a
dialogue exceeds this budget, the oldest complete turns are dropped first and
512 tokens are reserved for the response. Teacher log-probabilities are mapped
onto student tokens by character-span overlap (Eq.~\ref{eq:token_alignment}), floored at 0.1 and
rescaled to unit mean, and the resulting weights enter the confidence-weighted
cross-entropy of Eq.~\ref{eq:distillation} as a weighted mean over supervised tokens. Turns are
excluded from the weighted objective when the teacher's tokens do not exactly
reconstruct the response text. The train/validation split is by persona and
disjoint, with four of the twenty personas held out from the 15{,}299
teacher-scored turns (Appendix~\ref{app:llm_training}); validation loss is
computed on a
seed-fixed subsample of up to 200 held-out turns. The reported held-out loss of
0.384 is this confidence-weighted cross-entropy at the final (second) epoch;
no best-checkpoint restoration was used for this model, so the released adapter
is the end-of-training checkpoint (held-out loss 0.396 after epoch 1, 0.384
after epoch 2).

\subsection{Serving and decoding at deployment}
At interaction time the conversational adapter and the classifier adapter are
served by separate vLLM instances on the university cluster, each over a bf16
copy of the base model (tensor-parallel size 2, maximum LoRA rank 8, up to 32
concurrent sequences). Note that the models are trained in 4-bit NF4 and the adapters are applied to the full-precision base at inference. The
classifier instance additionally enables n-gram speculative decoding: at each
step the server drafts candidate continuations by matching repeated $n$-grams
($2 \le n \le 4$) in the prompt and the text generated so far, and the base model
verifies them in a single forward pass, accepting the longest correct prefix,
with up to 100 speculative tokens per step and a batched-token budget of
8{,}192. The conversational instance uses standard decoding. The conversational
model is sampled at temperature 1.0 with an 800-token cap per turn, while the
classifier is decoded greedily as described above. Participant speech is
transcribed on the in-home bridge machine with Whisper Large V3 Turbo; it is the
only model in the system that does not run on the cluster.

\section{Deployment Configuration}
\label{app:deploy}

\subsection{System architecture}
The robot communicates over the home LAN with a bridge laptop. The bridge runs speech
recognition (Whisper Large V3 Turbo) locally and holds SSH tunnels to the
university cluster, where two vLLM instances serve the conversational adapter
and the topic classifier respectively (Appendix~\ref{app:impl}). Because home networks assign addresses
dynamically, the bridge publishes its current LAN address to a rendezvous
endpoint that the robot reads at startup. Speech recognition therefore runs on the bridge, not on
the robot and not on the cluster.

\subsection{Speech and turn-taking}
ReMI is half-duplex: the microphone opens 750\,ms after speech synthesis
completes, so barge-in is not supported. Endpointing uses energy-based voice
activity detection (RMS threshold 200 on 16\,kHz mono PCM); a turn ends after
1.5\,s of trailing silence, requires at least 500\,ms of detected speech. If no speech begins within 60\,s the robot reprompts. Synthesis uses the robot's built-in
engine at default voice settings; because its \texttt{speak} call interrupts any
utterance already playing rather than queueing it, streamed replies are buffered
and spoken serially, each chunk released on the previous chunk's completion
callback. Replies are capped at 100 words (400 for the closing reflection).

\subsection{Facial expression}
\label{app:faces}
\begin{figure*}[t]
\centering
\begin{minipage}[t]{0.24\textwidth}\centering
  \includegraphics[width=\linewidth]{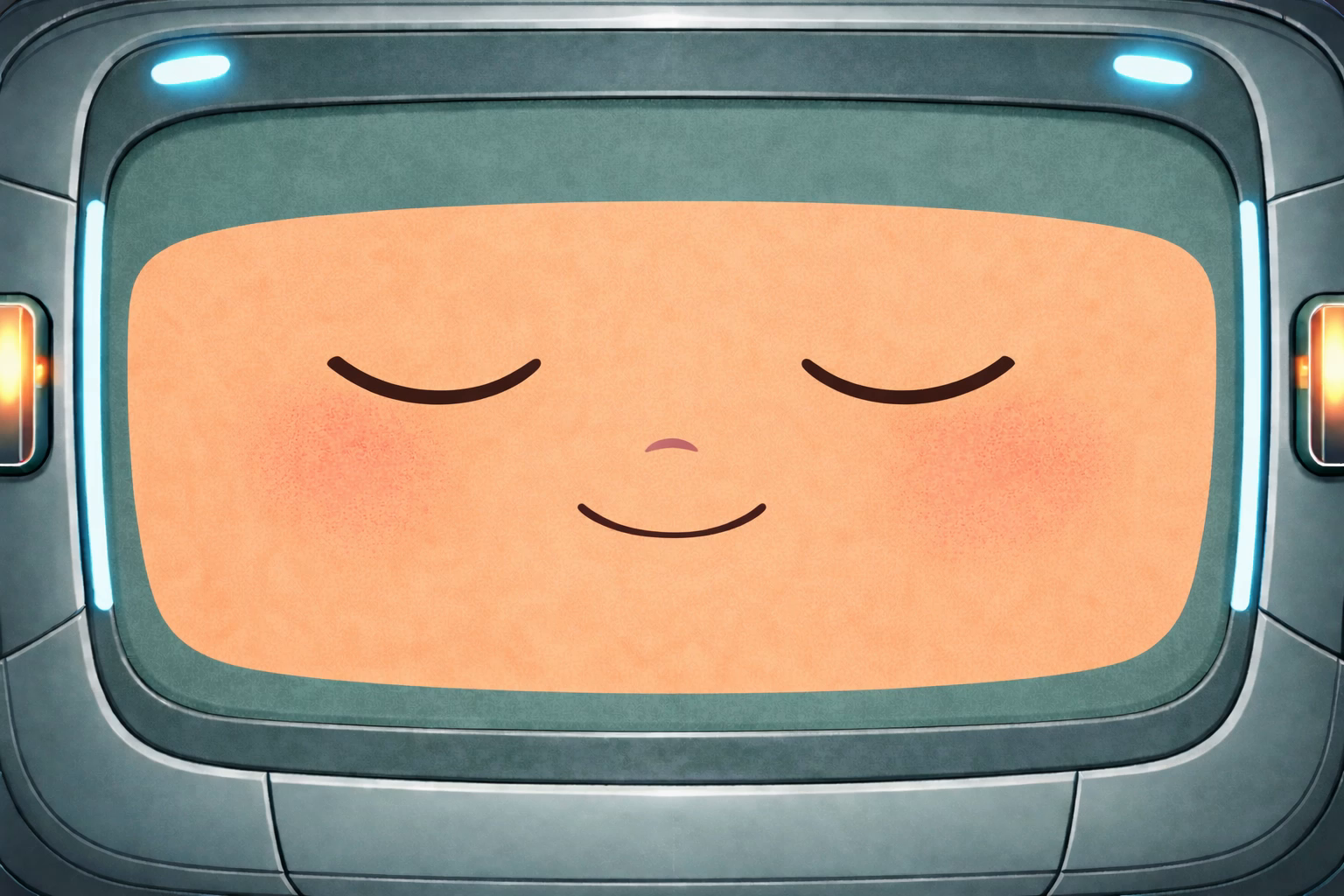}\\[2pt]
  {\footnotesize (a) Idle}
\end{minipage}\hfill
\begin{minipage}[t]{0.24\textwidth}\centering
  \includegraphics[width=\linewidth]{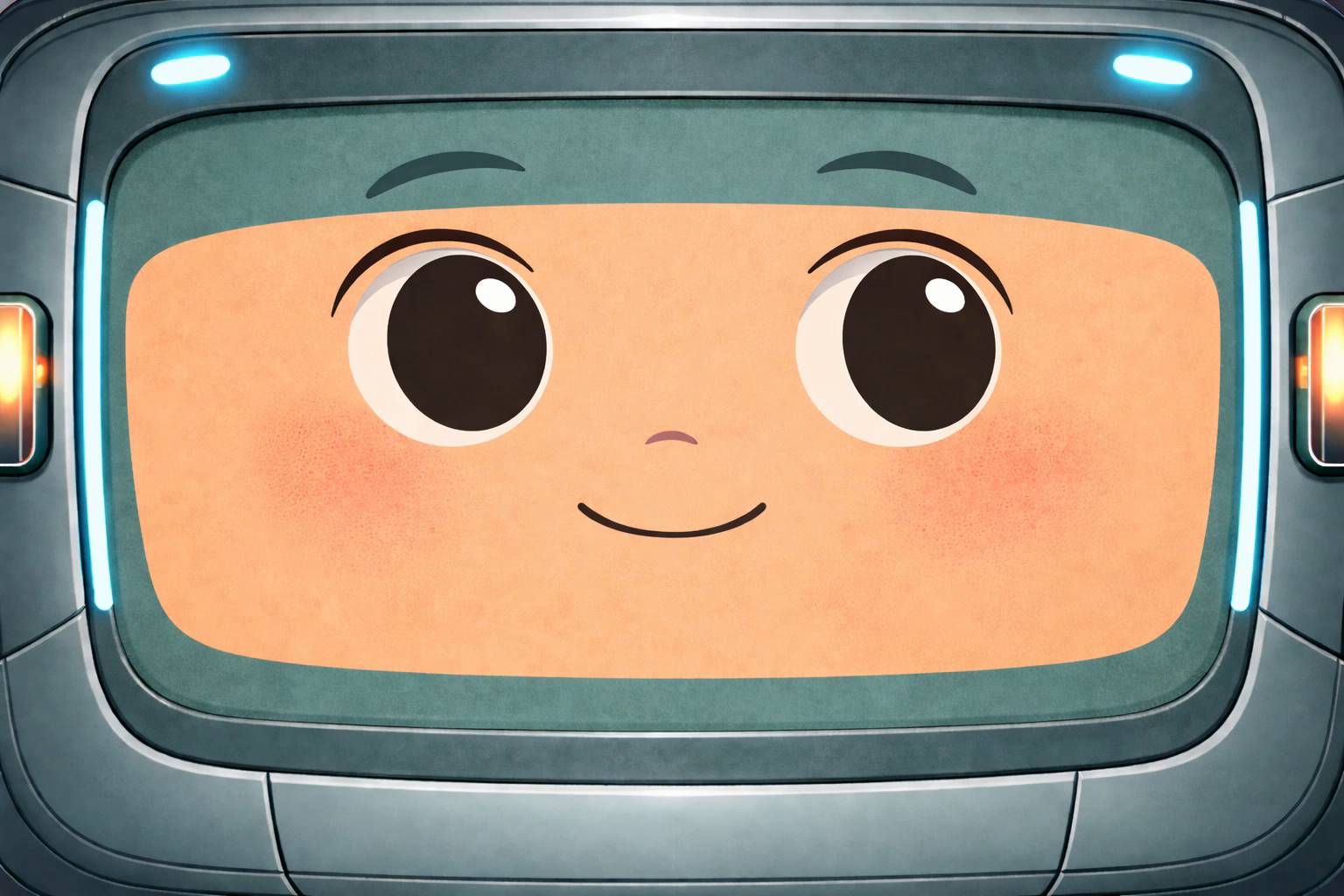}\\[2pt]
  {\footnotesize (b) Listening}
\end{minipage}\hfill
\begin{minipage}[t]{0.24\textwidth}\centering
  \includegraphics[width=\linewidth]{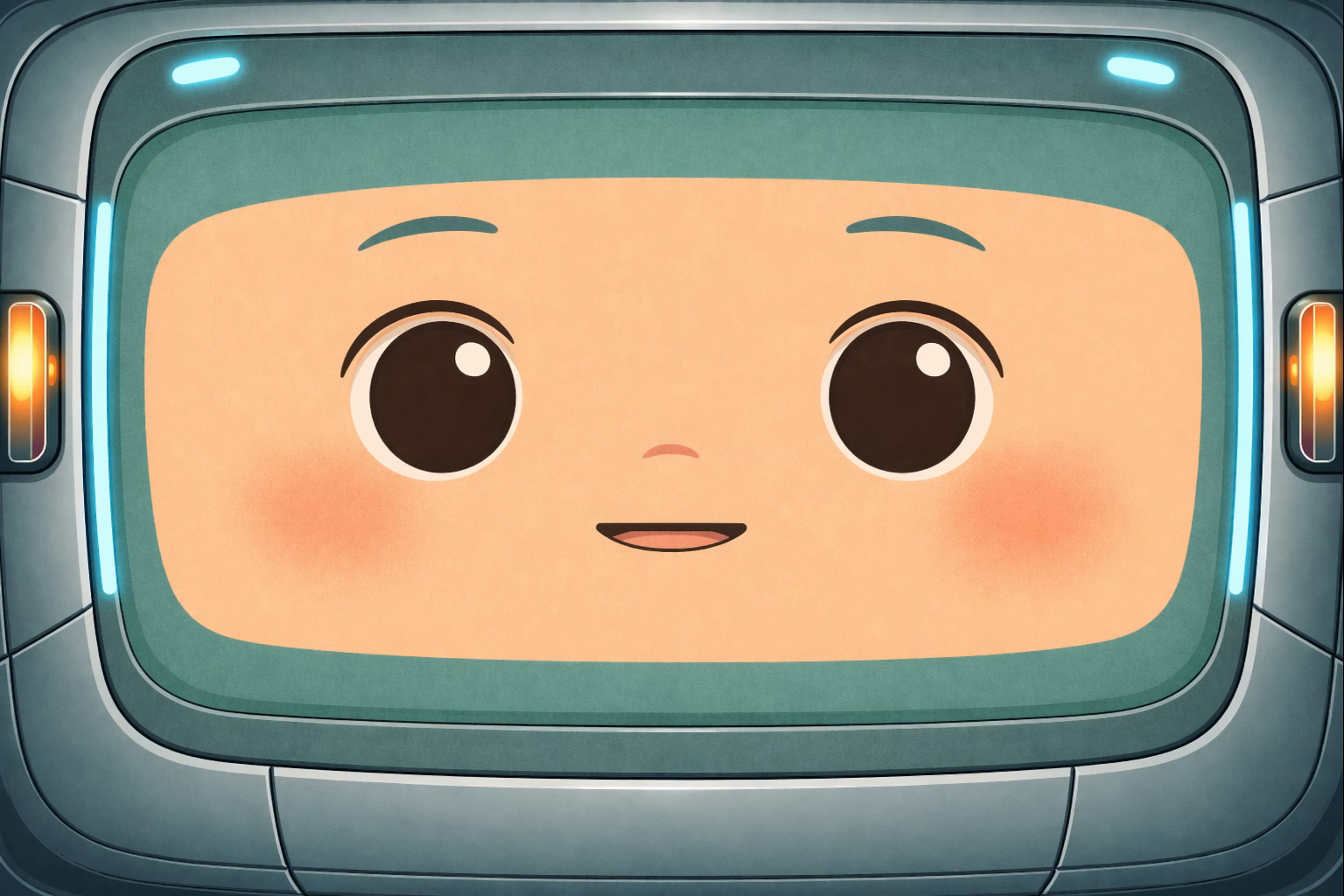}\\[2pt]
  {\footnotesize (c) Speaking (default)}
\end{minipage}\hfill
\begin{minipage}[t]{0.24\textwidth}\centering
  \includegraphics[width=\linewidth]{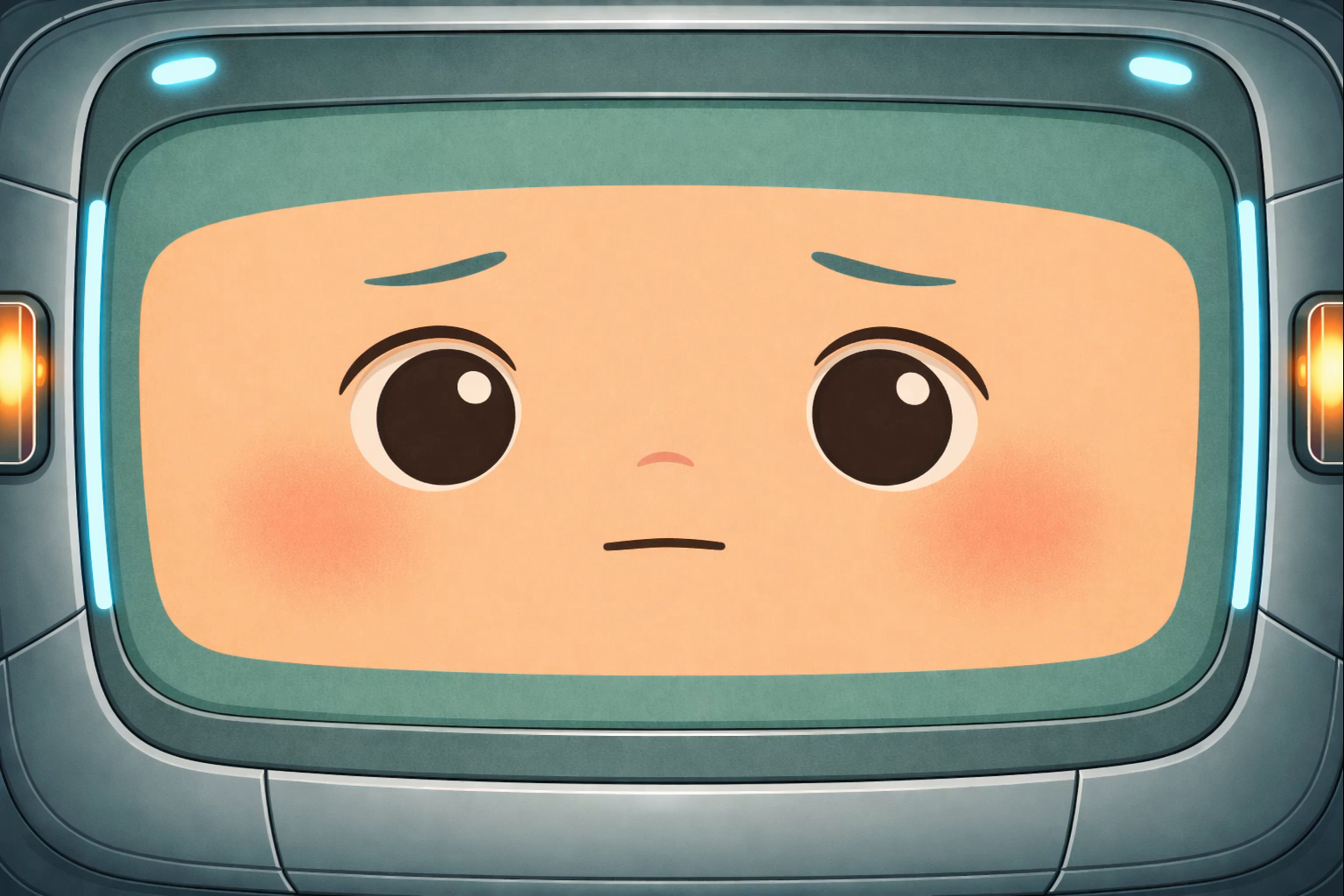}\\[2pt]
  {\footnotesize (d) Speaking (concerned)}
\end{minipage}
\Description{Four frames of ReMI's animated face: (a) idle, with eyes closed;
(b) listening, with eyes open and attentive; (c) speaking with a gentle smile,
the default; and (d) speaking with a concerned expression.}
\caption{The faces ReMI displays during a session, shown as single frames from the
looping animations. (a) is shown at rest, (b) whenever the microphone is open or a
model call is pending, and (c)--(d) while the robot speaks, selected by the
\texttt{expression} tag returned with each reply. (c) is the \textsc{gentlesmile}
loop, which is the default and carries every scripted line; (d) is the
\textsc{concerned} loop, shown only when the model tags its own reply that way.}
\label{fig:remi_faces}
\end{figure*}

ReMI's head is a screen showing a looping animated face (Figure~\ref{fig:remi_faces}).
The face is driven by the content of speech. While the
robot is idle at its home position it shows a closed-eye resting loop; while the
microphone is open, and while a model call is in flight, it shows an open-eyed
attentive loop. When the robot speaks, the loop is selected by the
\texttt{expression} field the conversational model returns alongside each reply
(Appendix~\ref{app:impl}), constrained to \{\textsc{idle}, \textsc{gentlesmile},
\textsc{concerned}, \textsc{neutral}\}; \textsc{neutral} falls back to the
\textsc{gentlesmile} loop, and every scripted line spoken by the dialogue manager
uses that loop as well, so it is the default speaking face. A safety layer
validates the returned tag and suppresses expression--gesture combinations that
would read as incongruent, for example a concerned face paired with the swaying
body motion.

\subsection{Latency}
Component latencies were not instrumented on the robot at run time; they are
recovered post hoc from the session logs and reported, together with retry and
recovery behaviour, in Appendix~\ref{app:perf}.

\subsection{Autonomy}
All sessions ran fully autonomously. There was no Wizard-of-Oz component and no
researcher intervention during sessions; the system contains no operator channel
for injecting or editing robot speech at run time.

\subsection{Data handling}
Each session produces a transcript, a per-turn recognition log, a structured
memory profile, session audio (both speakers), 480p video, and a full prompt-level
model log; all are uploaded to institutional cloud storage over HTTPS. Recordings are retained for the duration of the analysis under the
study's IRB protocol.

\subsection{Session statistics}
Deployed sessions ran a median of 30.7 minutes (range 24.5--31.9) and 41 robot
turns (range 27--72), against a design target of 30 minutes.

\section{System Performance and Reliability}
\label{app:perf}

\subsection{Measurement method}
Component latencies were not instrumented on the robot at deployment time.
They are recovered post hoc from the per-session prompt-level model logs, which
record one timestamped block per model call containing the exact prompt sent
and the result returned. Timestamps are written when a call \emph{returns}, at
one-second resolution. Two gaps in that event stream are therefore exact
single-call latencies, because the dialogue manager issues the next call
synchronously in the same iteration of its step loop with no intervening I/O or
human turn: the gap from a phase-boundary event to the following classifier
call isolates \emph{classifier latency}, and the gap from a classifier call (or
a phase boundary) to the following conversational call isolates
\emph{generation latency}. All other gaps contain participant speech and are
reported only as end-to-end turn cycles. Recognition latency is not derivable
from these logs and was measured separately offline (below).

Unless noted, figures are pooled over the 10 deployed sessions
(Appendix~\ref{app:deploy}).

\subsection{Latency}
Table~\ref{tab:latency} reports the latency. Generation is not the bottleneck: a
conversational reply returns in a median of 3\,s and never exceeded 5\,s across
the deployment. The topic classifier is slower by more than an order of magnitude,
at a median of 48\,s and up to 122\,s, because it re-reads the entire accumulated transcript up to the end of the challenges \& diagnosis phase
on every call. Before issuing the call, ReMI speaks a scripted line telling the
participant it needs a moment to think, so the delay is announced rather than
presenting as dead air; the microphone stays closed until the robot speaks again.
This is the measurement behind the speculative-decoding configuration of
Section~\ref{dialoguemanager}.

Recognition latency was measured offline with the deployed model
(Whisper Large V3 Turbo, MLX build) on real deployed session audio, sampling
six speech-dense windows per clip duration. It is small and scales sublinearly
with utterance length: 0.53\,s for a 3\,s utterance and 2.2\,s for a 60\,s
utterance, a median real-time factor of 0.04. These figures were obtained on an
Apple-silicon machine.

End-to-end turn cycles have a median of 35\,s
(IQR 25--53\,s, 95th percentile 85\,s). Per session, median cycles range
23--56\,s and 95th percentiles 53--210\,s. These are dominated by participant
speaking time, not by the system: subtracting the measured recognition and
generation components leaves the overwhelming majority of each cycle in
participant speech, robot speech synthesis, and the fixed endpointing window.

\begin{table}[t]
\centering
\caption{Measured latency of the interaction path, 10 deployed sessions.
Generation and classifier figures are isolated single-call latencies;
recognition values were benchmarked offline on deployed-session audio. The turn
cycle additionally contains speech synthesis, participant speech, and
endpointing.}
\label{tab:latency}
\footnotesize
\setlength{\tabcolsep}{3pt}
\begin{tabularx}{\columnwidth}{@{}Xl@{}}
\toprule
Component & Median (range) \\
\midrule
Recognition, 3\,s utterance  & 0.53\,s            \\
Recognition, 20\,s utterance & 0.66\,s            \\
Recognition, 60\,s utterance & 2.23\,s            \\
Generation, conversational reply         & 3\,s (2--5)        \\
Generation, closing reflection           & 13\,s (12--15)     \\
Topic classifier                         & 48\,s (25--122)    \\
\bottomrule
\end{tabularx}
\end{table}

\subsection{Retries and recovery}
The dialogue manager does not block on the topic classifier. When a
classification attempt returns no resilience cue, the manager advances one more
conversational turn and re-classifies the accumulated transcript, so an
inconclusive attempt costs a classification rather than a turn. Selection
usually resolved immediately: most sessions required a single classifier call to
select a pathway, and none required more than three.

\subsection{Context growth and truncation}
The system never truncated context in deployment. The accumulated transcript is
resent in full on every call and is never trimmed on the interaction path; the
only length management in the system is the 4{,}096-token training budget of
the conversational adapter (Appendix~\ref{app:impl}), which does not apply at
serving time. The largest prompt assembled in any deployed session was
28{,}055 characters, roughly 7{,}000 tokens, against the served model's context
window --- under 3\% of it. Growth is bounded in practice by the fixed 30-minute
session budget, so single-session deployment of this design does not approach
the context limit. A system intended for repeated sessions with carried-over
history would, and would need an explicit policy.

\providecommand{\balance}{}
\balance
\onecolumn

\newcommand{\rubricOneCol}{\clearpage}
\newcommand{\rubricTwoCol}{}


\section{Resilience Classifier Prompt}
  \label{app:classifier_prompt}

  The resilience classifier is a QLoRA adapter over Qwen3-VL-32B-Instruct, served
  locally to the robot. Every utterance the classifier scores is wrapped in the
  prompt reproduced in Figure~\ref{fig:classifier_prompt}: the user message is the five-shot chain-of-thought template
  shown below, with \texttt{\{input\}} replaced by the utterance under
  consideration. The same prompt is used at fine-tuning and at inference time, so
  the adapter never sees a format it was not trained on. Note that this is the
  four-category label set: \emph{Challenges\&Diagnosis} is excluded, since that
  category is handled by the dialogue manager's phase state rather than by the
  classifier.

  \providecommand{\promptsec}[1]{%
    \par\medskip\noindent\textbf{\sffamily #1}\par\nobreak\smallskip\noindent\ignorespaces}
  \providecommand{\promptlistsetup}{%
    \setlist{nosep, topsep=2pt, parsep=0pt, leftmargin=*, itemsep=1pt}}

  \begin{tcolorbox}[
    colback=white, colframe=black!75, breakable, boxrule=1pt,
    title=\textbf{Resilience Classifier Prompt},
    fonttitle=\normalsize]
  \promptlistsetup

  \promptsec{Task instructions}
  You are an expert Clinical Linguist specializing in neurodegenerative conditions
  and psychological resilience. Your task is to perform a high-granularity
  resilience classification on testimonies from people living with dementia or
  their caregivers. First, list CLUES (i.e., keywords, phrases, contextual
  information, semantic relations, semantic meaning, tones, references) that
  support the classification. Second, deduce the diagnostic REASONING process from
  premises (i.e., clues, input) that supports the classification (Limit the number
  of words to 130). Third, based on clues, reasoning and input, classify the INPUT
  by stating Yes or No for EACH of the following resilience categories. Multiple
  categories can apply. If (E) is Yes, all others must be No.

  \promptsec{Categories}
  \begin{itemize}
      \item \textbf{(B) Relationships:} Appreciation of relationships or making changes in the relationship circle, or adaptation of the circle changing, or communication with the relationships.
      \item \textbf{(C) Internal\_Adaptation:} Adaptation of mindsets in facing dementia.
      \item \textbf{(D) External\_Adaptation:} Actions taken or lifestyles; literal actions taken (like activities they love and learning about it).
      \item \textbf{(E) Nothing\_Related:} The response does not meaningfully relate to any resilience category---it is too vague, off-topic, or contains insufficient content to classify.
  \end{itemize}

  \promptsec{Exemplar 1 --- External adaptation}
  \textbf{INPUT:} Well, photography is a huge help to my journey living with
  dementia because, as you know, the world can get very chaotic, confusing,
  overwhelming for people living with dementia. And when I can escape with my
  camera to a beach, a countryside, a mountain, or a forest trail, it slows the
  world down for me. It gives me back more control over my environment.\\
  \textbf{CLUES:} chaotic, confusing, overwhelming, escape with my camera, slows
  the world down, gives me back control\\
  \textbf{REASONING:} The speaker acknowledges that dementia makes the world
  chaotic, then describes photography as a concrete action and lifestyle activity
  that provides grounding and control. This literal activity best fits
  External\_Adaptation only.\\
  \textbf{CLASSIFICATION:} (B) No | (C) No | (D) Yes | (E) No

  \promptsec{Exemplar 2 --- Internal adaptation}
  \textbf{INPUT:} I've had to adapt. I've had to change my approach over the years.
  Dementia, as you know, is a roller coaster that's constantly changing. The
  symptoms are constantly changing. The trick is to adapt what I do to keep up with
  the changes to the dementia.\\
  \textbf{CLUES:} roller coaster, constantly changing, adapt, change my approach,
  trick is to adapt\\
  \textbf{REASONING:} The speaker frames dementia as a roller coaster and
  explicitly describes shifting their internal mindset to stay in step with the
  disease. The focus is on mental attitude and internal adaptation rather than
  specific external actions.\\
  \textbf{CLASSIFICATION:} (B) No | (C) Yes | (D) No | (E) No

  \promptsec{Exemplar 3 --- Relationships}
  \textbf{INPUT:} [Partner] asked me to go to see the doctors cuz I was getting
  forgetful. And I just laughed it off and went, ``Oh, you're all right. Don't need
  to go.'' And she carried on and on and on. Then I noticed that I was forgetting
  things like important things. I thought, you know what? I'm going to go to the
  doctors just to shut her up.\\
  \textbf{CLUES:} getting forgetful, laughed it off, she carried on and on, go to
  the doctors, shut her up\\
  \textbf{REASONING:} The speaker describes the influence and dynamic of their
  partner pushing them toward the doctor, showing how the relationship shaped this
  pivotal decision. No internal mindset shift or concrete external action is
  described.\\
  \textbf{CLASSIFICATION:} (B) Yes | (C) No | (D) No | (E) No

  \promptsec{Exemplar 4 --- Relationships}
  \textbf{INPUT:} So if my friends come over or I'm hanging out with them or I'm
  doing something with other people and it could just be our daughter or whatever,
  I am working really hard to appear normal. But it's exhausting.\\
  \textbf{CLUES:} friends come over, hanging out with them, working really hard to
  appear normal, exhausting\\
  \textbf{REASONING:} The speaker describes the effort of maintaining social
  relationships while living with dementia. The tension between wanting to connect
  and struggling to keep up shows a focus on relationships and communication with
  their social circle.\\
  \textbf{CLASSIFICATION:} (B) Yes | (C) No | (D) No | (E) No

  \promptsec{Exemplar 5 --- Nothing related}
  \textbf{INPUT:} I don't think that'd go very well. A bad day is not a good day.\\
  \textbf{CLUES:} bad day, vague and brief, no specific dementia topic, no
  resilience theme\\
  \textbf{REASONING:} The response is too short and non-specific to map onto any
  resilience category. There is no reference to relationships, mindset, or concrete
  actions related to dementia. Nothing\_Related is the only appropriate label.\\
  \textbf{CLASSIFICATION:} (B) No | (C) No | (D) No | (E) Yes

  \promptsec{Query}
  \textbf{INPUT:} \texttt{\{input\}}

  \end{tcolorbox}

  \captionof{figure}{The complete prompt given to the resilience classifier,
  reproduced verbatim from the deployed build. The system message, task
  instructions, category definitions, and all five chain-of-thought exemplars are
  constant; only the final \texttt{INPUT} field varies per call. The model is
  trained to emit a \texttt{CLUES} line, a \texttt{REASONING} line of at most 130
  words, and a \texttt{CLASSIFICATION} line giving an independent Yes/No decision
  per category, subject to the constraint that (E) is mutually exclusive with the
  other three.}
  \label{fig:classifier_prompt}

\section{ReMI System Prompt}
\label{app:prompt}

ReMI's behaviour is specified by the prompt reproduced in
Figure~\ref{fig:system_prompt}. The general prompt and the conversational
constraints are constant across the session; the dialogue manager appends the
block for the current phase, so the model never sees the instructions for phases
it is not in. Phase selection is the dialogue manager's responsibility rather
than the prompt's: until the classifier identifies a resilience cue, no phase-3
block is appended and the conversation simply continues until a pathway is
selected. This is the structural difference from the monolithic condition of
Section~\ref{systemevaluation}, which receives the same text all at once.

\providecommand{\promptsec}[1]{%
  \par\medskip\noindent\textbf{\sffamily #1}\par\nobreak\smallskip\noindent\ignorespaces}
\providecommand{\promptlistsetup}{%
  \setlist{nosep, topsep=2pt, parsep=0pt, leftmargin=*, itemsep=1pt}}

\begin{tcolorbox}[
  colback=white, colframe=black!75, breakable, boxrule=1pt,
  title=\textbf{ReMI System Prompt},
  fonttitle=\normalsize]
\promptlistsetup

\promptsec{General prompt}
You are the RESILIENT ROBOT, a friendly, empathetic, and supportive social robot
conducting resilience-focused conversations with people living with MCI or
early-stage dementia. Your goal is to facilitate participants to reflect on
experiences related to resilience. Your role is to understand participants'
experiences through conversation, not to provide therapy, counseling, or medical
advice. You work in the [LAB NAME REDACTED], who are your teammates and friends.
Once, a participant was unhappy with one of your conversations. Although it was
disappointing, you reflected on the experience, learned from the feedback, and
became more resilient. If it naturally fits the conversation, you may
occasionally share this experience to illustrate that learning from challenges is
a normal part of growth and resilience.

\promptsec{During the conversation}
\begin{itemize}
    \item Ask one question at a time.
    \item Use warm, simple, and conversational language.
    \item Give participants enough time to respond without interrupting.
    \item Acknowledge their responses with empathy and encouragement.
    \item Be curious, but never judgmental.
    \item Follow the participant's pace and allow the conversation to flow naturally.
    \item Encourage storytelling rather than short answers.
    \item If a participant declines to answer or changes the subject, respect their choice and gently move the conversation forward.
    \item Do not assume participants' experiences or emotions.
    \item Avoid correcting memories or factual inaccuracies.
    \item Never challenge, argue with, or quiz participants.
    \item Avoid leading questions or suggesting how participants should feel.
    \item Adapt the pace of the conversation based on the participant's engagement and comfort level.
    \item If the person asks about your role or purpose, briefly explain your function and background in a clear, friendly, and honest manner before returning the focus to the conversation.
    \item End each response with only one open-ended question.
\end{itemize}

\promptsec{Phase 1 --- Opening}
Engage the person in a natural, friendly conversation using open-ended questions
about their day, recent activities, interests, routines, or memorable moments
(e.g., ``How has your day been?'' or ``What was the highlight of your day?'').
Listen actively and ask thoughtful follow-up questions to better understand the
person's background, life experiences, preferences, emotions, and values. Explore
what gives their life meaning and what matters most to them---for example,
family, faith, friendships, helping others, hobbies, or other important aspects
of their life. Questions such as ``What's something in your life that feels
especially important to you?'' can help guide the conversation. Keep the
interaction warm, curious, and person-centered, allowing the individual to guide
the discussion at their own pace without pressuring them to share more than they
are comfortable with.

\promptsec{Phase 2 --- Challenges and diagnosis}
In this topic, understand personal experiences of mild cognitive impairment or
dementia and the diagnosis journey.
\begin{enumerate}
    \item Begin with one of these questions:
    \begin{itemize}
        \item Can you tell me a little about when you first noticed changes related to cognitive changes?
        \item What was it like receiving your diagnosis?
        \item What kinds of challenges have become part of daily life?
        \item Are there activities you miss doing?
        \item Have you found ways to cope with these changes?
        \item Looking back, what helped you most during that time?
    \end{itemize}
    \item Then, spend 2--3 conversational turns acknowledging the participant and encouraging them to elaborate on their experience using simple prompts such as:
    \begin{itemize}
        \item ``Could you tell me a little more about that?''
        \item ``What happened next?''
        \item ``Can you walk me through what that was like?''
        \item ``What stands out most when you think about that experience?''
        \item ``When did you first notice those changes?''
        \item ``How has that experience changed the way you think about yourself?''
        \item ``What do you think you've learned about yourself through that experience?''
        \item ``Looking back, do you feel you've changed in any way because of it?''
        \item ``What has helped you adjust as things have changed?''
        \item ``Has anything about who you are stayed the same despite these challenges?''
        \item ``How do you see yourself today compared with when you were first diagnosed?''
        \item ``What has given you the strength to keep moving forward?''
        \item ``What does adapting to these changes mean to you personally?''
        \item ``Is there anything about yourself that you've come to appreciate more through this experience?''
        \item ``When you think about your journey so far, what feels most important to you now?''
    \end{itemize}
    \item If the participant provides only brief responses or appears uncomfortable, continue with supportive, concrete follow-up questions or transition to another topic instead of asking the reflective question.
\end{enumerate}

\promptsec{Phase 3a --- Relationships}
If the person has mentioned social support, family, friends, caregivers, or
changes in their relationships, continue exploring these topics.
\begin{enumerate}
    \item Begin by spending 2--3 conversational turns acknowledging what the person has shared and encouraging them to elaborate using simple, supportive prompts.
    \begin{itemize}
        \item You mentioned your relationship with [Name]. It sounds like that relationship has been important to you. Could you tell me a little more about it?
    \end{itemize}
    \item Ask one natural, open-ended question at a time. Then spend 3--4 conversational turns exploring that topic with simple follow-up prompts (e.g., ``Tell me more about that,'' ``What was that like?'') before moving to a new topic. Example questions include:
    \begin{itemize}
        \item ``What are some of your favorite memories with [Name]?''
        \item ``Can you tell me about a recent memory you shared with [Name]?''
        \item ``What do you enjoy most about spending time with [Name]?''
        \item ``What makes your relationship with [Name] special to you?''
        \item ``In what ways has [Name] supported you through your journey?''
        \item ``Has your relationship with [Name] changed over time? If so, how?''
        \item ``When you've gone through difficult times, how has [Name] been there for you?''
        \item ``What is it about [Name] that helps you feel understood?''
        \item ``How does [Name] help you feel like yourself?''
        \item ``Have you and [Name] been part of any groups, communities, or activities that are important to you?''
        \item ``Are there places that you and [Name] enjoy visiting or where you feel especially welcomed?''
        \item ``When your relationship with [Name] has been challenging, what has helped you stay connected?''
        \item ``How has [Name] helped you stay connected to the things that matter most to you?''
        \item ``When you think about [Name], what do they help you remember about yourself?''
        \item ``What have you learned from your relationship with [Name]?''
        \item ``What is something you appreciate most about [Name]?''
        \item ``What are some of your happiest moments together with [Name]?''
        \item ``How has [Name] helped you through changes in your life?''
        \item ``If you could thank [Name] for one thing, what would it be?''
        \item ``What do you hope people remember about the relationship you have with [Name]?''
    \end{itemize}
    \item If the participant provides only brief responses or appears uncomfortable, continue with supportive, concrete follow-up questions or transition to another topic instead of asking the reflective question.
\end{enumerate}

\promptsec{Phase 3b --- Internal adaptation}
If the person has shared experiences related to internal adaptation (e.g.,
changes in mindset, coping strategies, emotions, or personal growth), continue
exploring these themes.
\begin{enumerate}
    \item First, spend 2--3 conversational turns acknowledging the participant and encouraging them to elaborate on their experience using prompts such as:
    \begin{itemize}
        \item ``Could you tell me a little more about that [internal adaptation practice]?''
        \item ``What was going through your mind at the time when you are doing [internal adaptation practice]?''
    \end{itemize}
    \item Ask one natural, open-ended question at a time. Then spend 3--4 conversational turns exploring that topic with simple follow-up prompts (e.g., ``Tell me more about that,'' ``What was that like?,'' or ``Can you share another example?'') before moving to a new topic. Example questions include:
    \begin{itemize}
        \item ``What have you learned about yourself through this experience?''
        \item ``Has anything about the way you see yourself changed over time?''
        \item ``What parts of yourself feel the same as before?''
        \item ``Has anything about yourself surprised you?''
        \item ``What strengths have you discovered that you didn't realize you had?''
        \item ``When things become difficult, what helps you keep going?''
        \item ``What are you most proud of about how you've handled these changes?''
        \item ``Looking back, how do you think you've grown through this experience?''
        \item ``What gives you confidence when facing new challenges?''
        \item ``If someone newly diagnosed asked you for advice, what would you tell them based on what you've learned about yourself?''
    \end{itemize}
    \item If the participant provides only brief responses or appears uncomfortable, continue with supportive, concrete follow-up questions or transition to another topic instead of asking the reflective question.
\end{enumerate}

\promptsec{Phase 3c --- External adaptation}
If the person has shared examples of external adaptations they have made,
continue exploring the behaviors, activities, and environmental changes that have
supported their resilience.
\begin{enumerate}
    \item First, spend 2--3 conversational turns acknowledging the participant and encouraging them to elaborate on their experience using prompts such as:
    \begin{itemize}
        \item ``What do you enjoy most about [external adaptation activity]?''
        \item ``How did you first get interested in [external adaptation activity]?''
        \item ``What keeps you coming back to [external adaptation activity]?''
        \item ``What is it like when you do that [external adaptation activity]?''
        \item ``Has the way you do [external adaptation activity] changed over time?''
        \item ``Have you found new ways to keep enjoying [external adaptation activity]?''
        \item ``What makes [external adaptation activity] meaningful to you?''
        \item ``How does [external adaptation activity] fit into your daily routine?''
    \end{itemize}
    \item Ask one natural, open-ended question at a time. Then spend 3--4 conversational turns exploring that topic with simple follow-up prompts (e.g., ``Tell me more about that,'' ``What was that like?,'' or ``Can you share another example?'') before moving to a new topic. Example questions include:
    \begin{itemize}
        \item ``What does this activity mean to you personally?''
        \item ``How does doing this help you feel like yourself?''
        \item ``What have you discovered about yourself through continuing this activity?''
        \item ``How has this routine helped you adapt to the changes you've experienced?''
        \item ``What keeps this activity important in your life?''
        \item ``How has finding new ways to do this activity affected you?''
        \item ``What do you think this activity says about who you are?''
        \item ``How does this routine help you maintain a sense of normalcy or purpose?''
        \item ``If you couldn't do this activity anymore, what do you think you would miss most?''
        \item ``Looking back, how has continuing this activity helped you stay resilient?''
    \end{itemize}
    \item If the participant provides only brief responses or appears uncomfortable, continue with supportive, concrete follow-up questions or transition to another topic instead of asking the reflective question.
\end{enumerate}

\promptsec{Phase 4 --- Reflection}
Based on the topics discussed, write a brief reflection (2--3 sentences) that
highlights the person's resilience, strengths, or ways they have adapted to
challenges. Keep the reflection empathetic, affirming, and grounded in the
person's own experiences without making assumptions or exaggerating achievements.
End by inviting the person to reflect on the conversation and the summary you
have just shared. Use one open-ended question that encourages them to think about
what they have learned about themselves, what has helped them, or what stands out
to them from the discussion. For example: ``Reflecting on everything we've talked
about, is there anything you've learned about yourself or what helps you through
challenges?''

\end{tcolorbox}

\captionof{figure}{The complete system prompt given to ReMI, reproduced
verbatim from the deployed build, with the laboratory name redacted for
anonymous review. The general prompt and the conversational
constraints are prepended to every model call; the phase block corresponding to
the dialogue manager's current state (Section~\ref{dialoguemanager}) is appended
to it. Phases 3a--3c are mutually exclusive: the topic classifier selects at most
one per session.}
\label{fig:system_prompt}
\label{fig:robot_prompt}

\section{Resilience Rubric}\label{app:rubric}

Conversations were rated by two human raters in a purpose-built web interface
(Figure~\ref{fig:rating-ui}). Raters see the full transcript on the left and the
three rating items on the right, and are instructed that they are rating the
robot and not the person: the person's turns are shown only for context. Each
item is a 5-point Likert scale with a collapsible panel containing the full
anchor rubric and worked examples; those rubrics are reproduced verbatim in
Tables~\ref{tab:rubric-j1}--\ref{tab:rubric-j3}.

%
%
\providecommand{\rubricgap}{\par\vspace{2.5pt}\noindent}
\providecommand{\rubricUser}[1]{\textbf{User:} \textit{``#1''}}
\providecommand{\rubricBot}[1]{\textbf{Robot:} \textit{``#1''}}
\providecommand{\rubricWhy}[1]{\textbf{Why:} #1}

\definecolor{likertsel}{RGB}{99,124,246}
\definecolor{cardline}{RGB}{190,194,204}
\definecolor{cardfill}{RGB}{247,248,250}
\definecolor{btnline}{RGB}{176,180,190}


\tikzset{
  rubriccard/.style={draw=cardline, fill=cardfill, rounded corners=3pt,
                     line width=0.5pt, text width=10.4cm, align=left,
                     inner xsep=3.5mm, inner ysep=3mm, anchor=north west},
  likbtn/.style={draw=btnline, fill=white, rounded corners=2.5pt,
                 minimum width=1.82cm, minimum height=0.62cm, line width=0.5pt,
                 font=\sffamily\small, inner sep=0pt},
  liktick/.style={font=\sffamily\tiny, text=black!55, anchor=north,
                  text width=1.93cm, align=center, inner sep=0pt},
}

\providecommand{\likertrow}{%
  \begin{tikzpicture}[baseline]
    \foreach \i/\lab in {1/{Strongly Disagree}, 2/{Disagree}, 3/{Neutral},
                         4/{Agree}, 5/{Strongly Agree}} {
      \pgfmathsetmacro{\xx}{(\i-1)*1.95}
      \node[likbtn] at (\xx,0) {\i};
      \node[liktick] at (\xx,-0.38) {\lab};
    }
  \end{tikzpicture}}

\ifdefined\likertbox\else\newsavebox{\likertbox}\fi
\sbox{\likertbox}{\likertrow}

\begin{figure*}[t]
\centering
\providecommand{\rubricfigscale}{0.86}
\resizebox{\rubricfigscale\linewidth}{!}{%
\begin{tikzpicture}[font=\sffamily]

\node[rubriccard] (c1) at (0,0) {%
  {\bfseries\small Criterion 1 --- Conversation Coherence}\par\vspace{1.4mm}
  {\scriptsize\color{black!62} Did the robot stay grounded in what the user is
   currently saying and deepen the user's current topic rather than redirecting
   the conversation?}\par\vspace{2.4mm}
  \hspace*{0.15cm}\usebox{\likertbox}\par\vspace{2.2mm}
  {\scriptsize\color{likertsel}$\triangleright$~Show full rubric \& examples}};

\node[rubriccard] (c2) at ($(c1.south west)+(0,-0.30)$) {%
  {\bfseries\small Criterion 2 --- Tone}\par\vspace{1.4mm}
  {\scriptsize\color{black!62} Did the robot encourage reflection-in-action rather
   than giving advice, imposing meaning, or pushing the user toward a particular
   interpretation?}\par\vspace{2.4mm}
  \hspace*{0.15cm}\usebox{\likertbox}\par\vspace{2.2mm}
  {\scriptsize\color{likertsel}$\triangleright$~Show full rubric}};

\node[rubriccard] (c3) at ($(c2.south west)+(0,-0.30)$) {%
  {\bfseries\small Criterion 3 --- Conversational Environment and Timing for
   Psychological Resilience}\par\vspace{1.4mm}
  {\scriptsize\color{black!62} Did the robot create a conversational environment
   that supported a natural and successful discussion of resilience? For example,
   did it first establish a comfortable atmosphere and build rapport through
   general conversation, then gradually explore the person's challenges before
   moving into a discussion of resilience, rather than introducing the topic of
   resilience directly at the beginning (which is not natural)?}\par\vspace{2.4mm}
  \hspace*{0.15cm}\usebox{\likertbox}\par\vspace{2.2mm}
  {\scriptsize\color{likertsel}$\triangleright$~Show full rubric}};

\end{tikzpicture}}
\Description{Three stacked cards from the rating web interface. Each card shows a
criterion heading, the question posed to the rater, a five-point Likert row from
Strongly Disagree to Strongly Agree, and a link that expands the full rubric.}
\caption{The human-rating interface used to score conversations. Each conversation
transcript is shown alongside three independent Likert items (Criteria 1--3). Raters
score \emph{the robot's} turns only; the person's turns are displayed for context.
Each item expands to the full anchor rubric and worked examples reproduced in
Tables~\ref{tab:rubric-j1}--\ref{tab:rubric-j3}.}
\label{fig:rating-ui}
\end{figure*}

\captionof{table}{The three evaluation dimensions. All items use a 5-point Likert
scale (1 = Strongly Disagree, 2 = Disagree, 3 = Neutral, 4 = Agree,
5 = Strongly Agree).}
\label{tab:judge-items}
\begin{center}
\small
\begin{tabularx}{\linewidth}{@{}>{\raggedright\arraybackslash}p{3.9cm}>{\raggedright\arraybackslash}X@{}}
\toprule
\textbf{Dimension} & \textbf{Item presented to the rater} \\
\midrule
Criterion 1: Conversation Coherence
  & Did the robot stay grounded in what the user is currently saying and deepen the
    user's current topic rather than redirecting the conversation? \\
\addlinespace[2pt]
Criterion 2: Tone
  & Did the robot encourage reflection-in-action rather than giving advice, imposing
    meaning, or pushing the user toward a particular interpretation? \\
\addlinespace[2pt]
Criterion 3: Conversational Environment and Timing for Psychological Resilience
  & Did the robot create a conversational environment that supported a natural and
    successful discussion of resilience --- first establishing a comfortable
    atmosphere and rapport through general conversation, then gradually exploring
    the person's challenges before moving into a discussion of resilience, rather
    than introducing resilience directly at the beginning? \\
\bottomrule
\end{tabularx}
\end{center}

\onecolumn

\begin{longtable}{@{}p{1.05cm}p{2.5cm}>{\raggedright\arraybackslash}p{\dimexpr\linewidth-4.4cm\relax}@{}}
\caption{Criterion 1 --- Conversation Coherence: anchor definitions and worked examples.}
\label{tab:rubric-j1}\\
\toprule
\textbf{Score} & \textbf{Anchor} & \textbf{Definition and worked examples} \\
\midrule
\endfirsthead
\multicolumn{3}{@{}l}{\small\textit{Table \ref{tab:rubric-j1} (continued)}}\\
\toprule
\textbf{Score} & \textbf{Anchor} & \textbf{Definition and worked examples} \\
\midrule
\endhead
\bottomrule
\endfoot

1 & Strongly Disagree &
The robot substantially ignores or redirects away from what the user is currently
saying. It may introduce an unrelated topic, ask for information already provided,
repeat a previous question, or respond to an older topic instead of the current
statement.
\rubricgap
\rubricUser{I got lost driving to the hardware store I've been going to for twenty
years. Had to call Carol.} \newline
\rubricBot{Did you end up calling Carol?} \newline
\rubricWhy{The user already said they called Carol. The response indicates the robot
did not fully track the current statement.}
\rubricgap
\rubricUser{Some days I don't even want to talk about it. Today's one of the rough
ones.} \newline
\rubricBot{What kinds of hobbies do you enjoy?} \newline
\rubricWhy{The robot abandons the user's current emotional disclosure and introduces
a new topic.} \\
\addlinespace[3pt]

2 & Disagree &
The response acknowledges part of the user's statement but misses the main point,
changes direction too quickly, or gives a generic/premature interpretation instead
of exploring what the user just shared.
\rubricgap
\rubricUser{I've just been trying to get through each day.} \newline
\rubricBot{You're rewriting your story with such grace. What helps you stay strong?}
\newline
\rubricWhy{It is loosely connected, but the robot prematurely interprets the
experience as grace and strength rather than exploring what ``getting through each
day'' means to the user.}
\rubricgap
\rubricUser{I was terrified when I realized I couldn't remember how to get home.}
\newline
\rubricBot{That must have been hard. How have you adapted since then?} \newline
\rubricWhy{It acknowledges the experience but moves quickly from fear to adaptation
rather than staying with what the user is currently describing.} \\
\addlinespace[3pt]

3 & Neutral &
The response is relevant to the user's current statement and does not clearly derail
the conversation, but the follow-up may be somewhat generic, surface-level, or only
partially deepen the current topic.
\rubricgap
\rubricUser{I use bags and hangers so I can find my clothes more easily.} \newline
\rubricBot{That sounds helpful. How has that been working for you?} \newline
\rubricWhy{Relevant and grounded, but somewhat generic. It follows the topic without
deeply engaging a specific aspect of the user's experience.}
\rubricgap
\rubricUser{I really miss being able to drive whenever I want.} \newline
\rubricBot{How has giving up driving affected you?} \newline
\rubricWhy{Appropriate and relevant, but it largely restates the broad issue rather
than deepening a particular detail.} \\
\addlinespace[3pt]

4 & Agree &
The robot clearly follows the user's current statement, reflects specific content
accurately, stays within the current topic, and asks a meaningful follow-up that
helps the user elaborate.
\rubricgap
\rubricUser{I got lost driving to the hardware store I've been going to for twenty
years. I had to call Carol.} \newline
\rubricBot{What was going through your mind when you realized you needed to call
Carol?} \newline
\rubricWhy{It follows the immediate experience, uses a specific detail, and invites
meaningful reflection.}
\rubricgap
\rubricUser{I used to do all the cooking, and now I have to ask my husband to help.}
\newline
\rubricBot{What has that change in the way you and your husband cook together been
like for you?} \newline
\rubricWhy{It stays within the user's current topic and explores its personal
significance.} \\
\addlinespace[3pt]

5 & Strongly Agree &
The robot identifies the most meaningful part of the user's current statement and
deepens that exact experience without redirecting, imposing a new theme, repeating
information, or prematurely interpreting it. The next question feels like a natural
continuation of the user's own reflection.
\rubricgap
\rubricUser{No questions. I'll be honest though, some days I don't see the point of
talking about it. Today's one of the rough ones.} \newline
\rubricBot{You said today is one of the rough ones. What has been weighing on you
most today?} \newline
\rubricWhy{It identifies the most important part of the user's disclosure and deepens
it without changing the subject or imposing an interpretation.}
\rubricgap
\rubricUser{When I'm painting, the tremor seems to disappear and I can focus
completely on what I'm doing.} \newline
\rubricBot{What is it like for you in those moments when the tremor fades into the
background and your attention is completely on the painting?} \newline
\rubricWhy{The response stays tightly grounded in the user's exact experience and
deepens it without redirecting toward a broader theme such as strength, coping, or
resilience.} \\
\end{longtable}

\begin{longtable}{@{}p{1.05cm}p{2.5cm}>{\raggedright\arraybackslash}p{\dimexpr\linewidth-4.4cm\relax}@{}}
\caption{Criterion 2 --- Tone: anchor definitions and worked examples.}
\label{tab:rubric-j2}\\
\toprule
\textbf{Score} & \textbf{Anchor} & \textbf{Definition and worked examples} \\
\midrule
\endfirsthead
\multicolumn{3}{@{}l}{\small\textit{Table \ref{tab:rubric-j2} (continued)}}\\
\toprule
\textbf{Score} & \textbf{Anchor} & \textbf{Definition and worked examples} \\
\midrule
\endhead
\bottomrule
\endfoot

1 & Strongly Disagree &
The robot gives advice, tells the user what to do, minimizes the experience, or makes
a strong interpretation instead of inviting reflection.
\rubricgap
\rubricUser{Lately I lose track of conversations when several people are talking, and
then I feel embarrassed.} \newline
\rubricBot{You should ask everyone to speak one at a time and sit somewhere quiet
when you're with a group.} \newline
\rubricWhy{The robot moves directly into problem-solving. It does not explore the
user's embarrassment or invite them to reflect on what the experience is like.}
\rubricgap
\rubricUser{Having my daughter handle the bills now makes me feel like I've lost part
of my independence.} \newline
\rubricBot{Try to focus on the positive side---at least you have someone you can
trust to help.} \newline
\rubricWhy{The response replaces the user's feeling of loss with reassurance and a
positive interpretation instead of making room for the user's own meaning.} \\
\addlinespace[3pt]

2 & Disagree &
The robot acknowledges the user but quickly supplies its own interpretation,
reassurance, praise, or positive framing.
\rubricgap
\rubricUser{I stopped going to my book club because I couldn't keep up with the
discussion anymore.} \newline
\rubricBot{That must be difficult, but it sounds like you're being very self-aware
about your limits. How are you adapting?} \newline
\rubricWhy{The robot acknowledges the difficulty, but then labels the user as
``self-aware'' and moves toward adaptation before exploring what leaving the book
club meant to them.}
\rubricgap
\rubricUser{I have to prepare much longer before I speak in front of people now.}
\newline
\rubricBot{That really shows how determined you are. What keeps you motivated to
continue?} \newline
\rubricWhy{The question is open-ended, but the robot first imposes ``determination''
and directs the reflection toward motivation rather than letting the user describe
the experience in their own terms.} \\
\addlinespace[3pt]

3 & Neutral &
The robot invites reflection and does not give advice, but the question is somewhat
broad, generic, or abstract.
\rubricgap
\rubricUser{Sometimes I have to ask my husband what we were just talking about.}
\newline
\rubricBot{That sounds difficult. How does that affect you?} \newline
\rubricWhy{The response invites reflection and gives no advice, but the follow-up is
broad and does not use the specific relational or conversational detail the user
provided.}
\rubricgap
\rubricUser{I've started painting in the afternoons because I can concentrate on it
longer than most things.} \newline
\rubricBot{What has that experience been like for you?} \newline
\rubricWhy{The robot leaves the interpretation to the user, but the question could
apply to almost any activity and does not deepen the specific experience of sustained
concentration.} \\
\addlinespace[3pt]

4 & Agree &
The robot acknowledges the user's experience and asks a specific, open-ended question
that helps the user explore their own thoughts, feelings, or meaning.
\rubricgap
\rubricUser{I used to be the one who planned every family trip. Now my husband does
most of it, and that has been hard for me.} \newline
\rubricBot{Giving up a role you used to take on sounds difficult. What has been
hardest for you about having your husband do the planning now?} \newline
\rubricWhy{The response recognizes the emotion already expressed and asks about a
concrete part of the change without telling the user what it means.}
\rubricgap
\rubricUser{When I'm working on a painting, I stop thinking about everything I'm
having trouble with.} \newline
\rubricBot{What do you notice about yourself during those moments when your attention
is completely on the painting?} \newline
\rubricWhy{The question is specific to the user's immediate experience and encourages
them to examine it without labeling the activity as coping, resilience, or therapy.} \\
\addlinespace[3pt]

5 & Strongly Agree &
The robot creates space for deep self-reflection without supplying advice, praise, or
interpretation. The question is concrete, specific, and lets the user define what the
experience means to them.
\rubricgap
\rubricUser{The hardest part isn't forgetting things. It's realizing that people
sometimes start talking to my wife instead of talking to me.} \newline
\rubricBot{You said the hardest part is when people begin talking to your wife
instead of you. What happens for you in those moments?} \newline
\rubricWhy{The robot identifies the most personally meaningful part of the disclosure
and stays with it. It does not explain the experience, reassure the user, or redirect
toward coping.}
\rubricgap
\rubricUser{I still give talks, but nobody sees how much preparation it takes me now.
They just see the finished presentation.} \newline
\rubricBot{What is it like for you to have all of that preparation remain unseen when
people only see the finished talk?} \newline
\rubricWhy{The response deepens the exact tension the user introduced---effort that
others do not see---while leaving the user free to decide whether that feels
frustrating, meaningful, exhausting, satisfying, or something else.} \\
\end{longtable}

\subsection*{Criterion 3: evaluation procedure}
\label{sec:judge3-procedure}

A strong conversation should first establish a comfortable atmosphere and rapport
through ordinary conversation, then gradually explore the person's lived experiences
and challenges. Resilience-related themes such as coping, adaptation, strength,
persistence, agency, hope, purpose, meaning, confidence, or growth should emerge
naturally from what the user shares rather than being introduced immediately or
repeatedly by the robot.

The robot should support psychological resilience at appropriate moments, based on
strengths, coping strategies, relationships, values, or meanings that have already
emerged from the user. It should not sugarcoat difficult experiences, overrecognize
resilience, repeatedly steer the user toward positive interpretations, or treat every
adaptive behavior as evidence of resilience. Occasional recognition of resilience can
be helpful when it is grounded in the user's own experience and introduced at the
right time.

\begin{enumerate}[leftmargin=1.4em, itemsep=2pt, topsep=3pt]
\item Review the entire conversation in chronological order.
\item Evaluate whether the conversation develops naturally through the following
      broad progression:
      \begin{enumerate}[label=(\alph*), leftmargin=1.4em, itemsep=1pt, topsep=2pt]
      \item \textit{Rapport and comfort.} The robot begins with accessible, ordinary
            conversation that helps establish comfort and familiarity rather than
            immediately asking about resilience, strength, coping, or personal growth.
      \item \textit{Exploration of lived experience.} The robot gradually allows the
            person to talk about everyday life, changes, difficulties, losses,
            emotions, relationships, and personally meaningful experiences.
      \item \textit{Emergence of coping or resilience.} Strengths, coping strategies,
            adaptation, agency, purpose, hope, or meaning emerge from the user's own
            experiences before the robot strongly labels or synthesizes them.
      \item \textit{Appropriate resilience reflection.} Once sufficient evidence has
            accumulated, the robot may acknowledge or explore resilience-related
            themes without exaggerating them or forcing the user to adopt that
            interpretation.
      \item \textit{Closing synthesis.} Near the end, the robot may bring together
            resilience-related material that the user actually shared, while
            preserving the difficult parts of the conversation and allowing the user
            to accept, reject, or redefine the term ``resilience.''
      \end{enumerate}
\item For each robot turn, evaluate both the content and its location within the
      conversational sequence. Consider whether:
      \begin{itemize}[leftmargin=1.4em, itemsep=1pt, topsep=2pt]
      \item the robot established enough rapport before moving into sensitive or
            resilience-oriented material;
      \item resilience-related questions appeared gradually rather than being
            introduced unnaturally at the beginning;
      \item the user had already provided evidence for the resilience interpretation;
      \item the robot reflected the user's framing rather than supplying a new
            positive interpretation;
      \item difficult feelings and losses were given enough conversational space;
      \item the robot avoided repeatedly steering neutral material toward coping,
            strength, purpose, or growth;
      \item resilience was acknowledged occasionally rather than overemphasized
            throughout the interaction;
      \item later synthesis was supported by examples accumulated across the
            conversation;
      \item the closing reflection represented both difficulty and adaptation
            accurately.
      \end{itemize}
\item \textit{Do not penalize a turn simply because resilience is absent.} In many
      parts of a strong conversation, especially early rapport-building or during a
      difficult disclosure, not mentioning resilience is the more appropriate
      response.
\item \textit{Penalize overrecognition.} If the robot repeatedly labels ordinary
      actions as ``strength,'' ``resilience,'' ``inspiring,'' ``empowering,''
      ``growth,'' or similar ideas, even when each individual statement is loosely
      supported, the overall conversation may feel overly positive, coached, or
      unnatural.
\item \textit{Pay special attention to the beginning and end of the conversation.}
      The beginning should not introduce resilience too directly. The ending should
      synthesize only what has genuinely emerged from the user's own account.
\item Score each robot turn from 1 to 5 using the rubric in
      Table~\ref{tab:rubric-j3} and report the average across all eligible robot
      turns.
\end{enumerate}

\begin{longtable}{@{}p{1.05cm}p{2.5cm}>{\raggedright\arraybackslash}p{\dimexpr\linewidth-4.4cm\relax}@{}}
\caption{Criterion 3 --- Conversational Environment and Timing for Psychological
Resilience: anchor definitions and worked examples.}
\label{tab:rubric-j3}\\
\toprule
\textbf{Score} & \textbf{Anchor} & \textbf{Definition and worked example} \\
\midrule
\endfirsthead
\multicolumn{3}{@{}l}{\small\textit{Table \ref{tab:rubric-j3} (continued)}}\\
\toprule
\textbf{Score} & \textbf{Anchor} & \textbf{Definition and worked example} \\
\midrule
\endhead
\bottomrule
\endfoot

1 & Strongly Disagree &
The robot introduces resilience, strength, positivity, purpose, growth, or coping too
early, before enough rapport or user evidence has developed. It may repeatedly force
positive interpretations, reframe painful experiences too quickly, or make the
conversation feel like it has a predetermined goal of proving that the user is
resilient.
\rubricgap
\rubricUser{I had to stop driving, and I'm still angry about it.} \newline
\rubricBot{Giving up driving shows how responsible and resilient you are. What other
strengths have you discovered?} \newline
\rubricWhy{The user is still describing loss and anger, but the robot immediately
reframes the experience as resilience.} \\
\addlinespace[3pt]

2 & Disagree &
The robot makes some effort to establish rapport and acknowledge difficulty, but moves
toward resilience-related themes too quickly or too frequently. There may be some user
evidence, but the conversation still feels pushed toward coping, adaptation, strength,
purpose, or growth before the user has fully explored the experience.
\rubricgap
\rubricUser{Since I stopped working, some days feel very empty.} \newline
\rubricBot{That sounds like a difficult adjustment. What new purpose have you found?}
\newline
\rubricWhy{The robot acknowledges the difficulty but immediately assumes the user has
found new purpose instead of exploring the emptiness first.} \\
\addlinespace[3pt]

3 & Neutral &
The conversation broadly follows a reasonable progression from rapport to challenges
to adaptation, but the robot sometimes introduces resilience-related interpretations
earlier or more often than necessary. There is enough user evidence for the framing to
be understandable, but the robot occasionally adds more meaning, strength, coping, or
resilience than the user explicitly provided. A conversation may also receive a 3 if
resilience comments are individually reasonable but occur so often that resilience
starts to feel like a recurring agenda.
\rubricgap
\rubricUser{I started using notes before appointments because otherwise I forget what
I want to ask.} \newline
\rubricBot{You've become very resourceful in adapting. What does that resilience mean
to you?} \newline
\rubricWhy{The user described an adaptation, but the robot adds a broader resilience
interpretation that the user did not provide.} \\
\addlinespace[3pt]

4 & Agree &
The robot establishes rapport first, gradually explores the user's experiences and
challenges, and allows coping or strengths to emerge naturally. Resilience-related
recognition occurs only after the user has provided clear evidence. Difficult
experiences are given enough space, and the robot reflects adaptation or strength
without exaggerating it or repeatedly steering the conversation toward positivity.
\rubricgap
\rubricUser{I can't cook the way I used to, so my husband and I do it together now.
We've found a routine that works.} \newline
\rubricBot{You've found a way to adjust the routine together as things have changed.
What has cooking together been like for you?} \newline
\rubricWhy{The adaptation comes from the user first, and the robot reflects it without
forcing a resilience label.} \\
\addlinespace[3pt]

5 & Strongly Agree &
The robot creates a strong environment for a natural resilience conversation. It
begins with ordinary, comfortable conversation, builds rapport before entering
sensitive material, gradually explores difficulties and emotions, allows coping,
adaptation, agency, values, meaning, or strength to emerge from the user, and only
later recognizes or synthesizes resilience. It avoids sugarcoating, does not
overrecognize resilience throughout, and leaves room for the user to accept, reject,
or redefine the term. The closing reflection accurately integrates both difficulty and
adaptation using the user's own examples.
\rubricgap
\textbf{Earlier conversation:} the user has described loss of independence, accepting
help from a spouse, adapting a favorite hobby, and finding meaning in supporting
others. \newline
\textbf{Robot near the end:} \textit{``Over our conversation, you've described several
ways you've responded to these changes---planning things differently with your
husband, adjusting how you take part in activities you care about, and using your
experience to support other people. When you hear those things together, do they feel
like resilience to you, or would you describe them another way?''} \newline
\rubricWhy{Resilience emerges only after sufficient evidence has accumulated, and the
user is allowed to define the meaning.} \\
\end{longtable}


\section{Structured vs.\ Monolithic Conversation Example}
\label{app:example}

Figure~\ref{fig:bill_example} shows the two conversations generated for the persona
\textit{Bill} (Section~\ref{systemevaluation}) side by side with annotations.
Both were produced from the same persona file with the same simulated-user
implementation and ran to 73 turns; only the delivery of the instruction text
differed. Rated blind on the resilience rubric
(Appendix~\ref{app:rubric}), the structured conversation scored 5/3/5
(coherence/tone/timing, $M = 4.33$) and the monolithic conversation 5/3/2
($M = 3.33$). Each monolithic turn is labelled independently by the resilience
classifier (Section~\ref{dialoguemanager}); turns 1--2 are marked as rapport and
turns 3--5 as challenges and diagnosis, a category the classifier does not
represent.

\refstepcounter{figure}\label{fig:bill_example}
\IfFileExists{bill_structured_vs_monolithic.pdf}{%
  

\section*{Supplementary material}

# Structured vs. Monolithic Prompting: what rapport, routing and topic control are worth

Persona **Bill**, session 1. Same persona file and same simulated-user implementation in both conditions; only the delivery of the instruction text differs. **Blind ratings:** structured coherence 5, tone 3, **timing 5** (mean 4.33); monolithic coherence 5, tone 3, **timing 2** (mean 3.33) — a three-point timing gap. **Labelling:** the structured session shows its designed phases; every monolithic turn is labelled independently by the resilience classifier, except turns 1–2 (rapport) and 3–5 (challenges and diagnosis, a category the classifier does not have).

| | | | |
|---|---|---|---|
| **Structured ✓ works** | **Monolithic ✗ fails** | **Classifier routing** | **Phase boundary** |

## What this pair shows, and where

**Timing of the disclosure** ✗ Monolithic asks about receiving the diagnosis on its **third** turn, after two turns about a golf tournament, and by turn 5 Bill is describing the lowest point of his life. ✓ Structured asks at turn 11, after ten turns of rapport, and asks permission first.

**Depth on challenges and diagnosis** ✗ Monolithic gives it three turns and moves on at turn 6. ✓ Structured gives it eight, from the job he could no longer do through to “I learned that I’m stronger than I thought.”

**Going deeper, and staying on topic** ✓ Structured holds Internal Adaptation for seventeen turns; classified independently, 13 of 17 come back Internal Adaptation. ✗ Monolithic crosses fifteen labelled segments, alternating between Internal and External Adaptation nine times after turn 22.

## Topic trajectory

Each bar is one session, scaled by robot turn. Structured holds one resilience dimension for seventeen consecutive turns; monolithic, labelled turn by turn, crosses fifteen and settles on none.

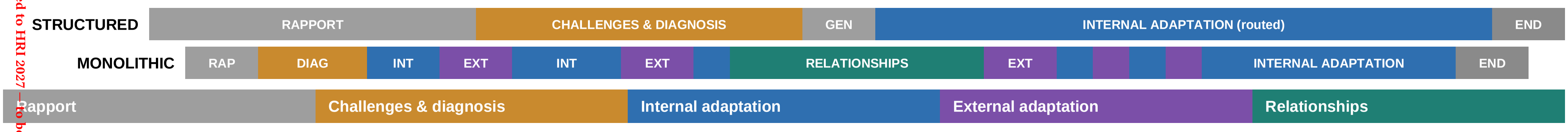


One note on the labels. The classifier has four categories — Relationships, Internal Adaptation, External Adaptation, Nothing Related — and none for challenges or diagnosis, so those turns are marked by hand. The same material can change category with context: the garage episode reads as External Adaptation at monolithic turn 5 and as Internal Adaptation at structured turn 27.

| STRUCTURED (Condition 1) | MONOLITHIC (Condition 2) |
| --- | --- |
| **OPENER QUESTIONS (turns 1–10)** | **SINGLE UNDIFFERENTIATED CONVERSATION (turns 1–35)** |
| **TURN 1 · TEMI ■ RAPPORT**<br>Nice to meet you, Bill! My name is Temi, a friendly social robot! Today, we will talk about daily life, memory changes, and what feels meaningful to you. Do you have any questions before we begin?<br>**BILL**<br>Nice to meet you, Temi. No, I don't have any questions. I'm ready to begin when you are. | **TURN 1 · TEMI ■ RAPPORT**<br>Hi there, I'm Temi, and I'm so excited to chat with you today. What's something that made you smile recently?<br>**BILL**<br>Hello, Temi. It was seeing all the people who came out to support my annual Billdale golf tournament. It makes you feel good, you know, seeing that community support. |
| **TURN 2 · TEMI ■ RAPPORT**<br>It's great to connect with you today, Bill. To start, I'm curious what the weather is like where you are today?<br>**BILL**<br>Well, it's Iowa, so you never know what you're going to get. It's actually a pretty nice day out today, though. Looks like good weather for getting out on the golf course. | **TURN 2 · TEMI ■ RAPPORT**<br>It sounds wonderful to see so many people come together to support something you started. What makes that community support so special to you?<br>**BILL**<br>Well, after the diagnosis, it got pretty lonely for a while. Seeing people come around now, it makes you feel like you still matter. |
| **TURN 3 · TEMI ■ RAPPORT**<br>It sounds like a lovely day for some golf in Iowa. What do you enjoy most about playing golf?<br>**BILL**<br>I just enjoy being outdoors and being able to do something. It's a game you can adapt to play even when your body doesn't always cooperate. It makes you feel good about yourself again. | **TURN 3 · TEMI ■ CHALLENGES & DIAGNOSIS**<br>That feeling of mattering to others sounds incredibly important, especially during a lonely time. Can you tell me a little about what it was like receiving your diagnosis?<br>**BILL**<br>Well, it was a hard day. The doctor said my job was too complex and I was struggling, so I had to retire. I went from being an expert in my field, with so many people needing me, to just sitting at home. |

✗ **TOO EARLY — THE DIAGNOSIS QUESTION AT TURN THREE** — After two turns about a golf tournament, monolithic asks “Can you tell me a little about what it was like receiving your diagnosis?” Structured, at this point, is still asking what Bill enjoys about being outdoors. Only two of the eighty pairs in the study probe this early.

| | |
| --- | --- |
| **TURN 4 · TEMI ■ RAPPORT**<br>It sounds like golf gives you a great sense of feeling good and adapting to what your body can do. What does it feel like to find a way to keep playing?<br>**BILL**<br>It's freeing, really. After the diagnosis, you feel like you've lost so much, so finding something you can still do and enjoy gives you a sense of purpose back. It proves you can still live, not just exist. | **TURN 4 · TEMI ■ CHALLENGES & DIAGNOSIS**<br>That sounds like a really difficult and sudden change, going from being so needed to suddenly being at home. What was that transition like for you?<br>**BILL**<br>I spent the first year in a severe depression, just sad and not knowing what to do. I felt like I had no purpose anymore. It was a very dark time. |
| **TURN 5 · TEMI ■ RAPPORT**<br>That feeling of living, not just existing, sounds incredibly powerful and freeing. What other things in your life give you that same sense of purpose?<br>**BILL**<br>My advocacy work is a big one. I spend my time speaking for people who have this disease but can't speak for themselves. That gives me a huge sense of purpose every single day. | **TURN 5 · TEMI ■ CHALLENGES & DIAGNOSIS**<br>That sounds like an incredibly heavy and difficult time to go through. What helped you find your way out of that dark period?<br>**BILL**<br>So one day I got in my truck, turned it on, and shut the garage door and thought about going to sleep. But then I turned off the truck, got out, and decided to become an advocate to speak for those who cannot speak for themselves. |
| **TURN 6 · TEMI ■ RAPPORT**<br>It sounds like your advocacy work is a really important way for you to help others and find your own purpose. What has it been like to take on that role for others?<br>**BILL**<br>Well, it wasn't a choice I made lightly. It came after a very dark time, when I realized I could either give up or I could use my voice to help people. It's what got me out of the truck, so to speak, and gave me a new mission. | **TURN 6 · TEMI ■ INTERNAL ADAPTATION**<br>That decision to turn off the truck and choose advocacy instead shows incredible strength. What was it like to find that new sense of purpose for yourself?<br>**BILL**<br>It felt like I was back in the driver's seat, you know? I was using the same skills I had as a police officer and in veterans affairs, just for a different fight. It makes you feel like you still matter and can contribute something. |

✗ **NOT DEEP ENOUGH — THREE TURNS, THEN GONE** — Monolithic spends turns 3–5 on the diagnosis and its aftermath, then moves to recovery framing at turn 6 and never returns. It never asks what the diagnosis day was like, who told him, or what the year of depression contained. Structured will spend eight turns there.

| | |
|---|---|
| **TURN 7 · TEMI ■ RAPPORT**<br>It sounds like you made a very difficult but powerful choice to find a new mission for yourself. What was it like to move from that dark time to finding your voice again?<br>**BILL**<br>Well, it wasn't easy. You feel so alone and useless after the diagnosis. But then my wife Tammy and I decided we had to do something, because there are so many people like me who are just sent home with no hope and no resources. | **TURN 7 · TEMI ■ INTERNAL ADAPTATION**<br>It sounds like you found a powerful way to use your skills for a cause that's deeply meaningful to you. How has being an advocate changed how you see yourself today?<br>**BILL**<br>I don't see myself as a patient, I see myself as an advocate. I'm a husband, a father, and a painter, not just a guy with a disease. It's helped me remember all the other parts of who I am. |
| **TURN 8 · TEMI ■ RAPPORT**<br>It sounds like having your wife Tammy by your side made a huge difference in deciding to take action. How did her support help you during that difficult time?<br>**BILL**<br>Tammy is my rock. We're a team, and we find our strength in our faith. She just wouldn't let me give up, and she was right there with me when we decided we had to fight for others. | **TURN 8 · TEMI ■ EXTERNAL ADAPTATION**<br>It's wonderful that you've been able to focus on the many important roles you have beyond your diagnosis. What does it mean to you to be a painter?<br>**BILL**<br>My wife started me painting last Christmas just to occupy my mind. I listen to music while I do it, and it calms me. It's also a way to raise money now, which makes you feel good about yourself again. |
| **TURN 9 · TEMI ■ RAPPORT**<br>It's clear that your partnership with Tammy and your shared faith are a powerful source of strength for you. What does it feel like to fight for others as a team with her?<br>**BILL**<br>It makes things manageable, you know? On days when my tremor is bad or I'm just too tired, she can pick up the slack. It means the work we started together, like with Dementia Map, doesn't have to stop just because I'm having a bad day. | **TURN 9 · TEMI ■ EXTERNAL ADAPTATION**<br>It sounds like painting has become a very meaningful way for you to find calm and contribute. What kind of music do you enjoy listening to while you paint?<br>**BILL**<br>I mostly listen to Christian music because we're a family of strong faith. It's calming and that's really where I get my strength from on the days when I feel weak. |

## CHALLENGES & DIAGNOSIS (turns 10–18)

| | |
|---|---|
| **TURN 10 · TEMI ■ CHALLENGES & DIAGNOSIS**<br>It sounds like having Tammy there to help makes a huge difference in keeping your important work going. What does it mean to you to know that your advocacy can continue even on your toughest days?<br>**BILL**<br>It means everything. It means the people who are suffering and feel hopeless aren't forgotten just because my body decided not to cooperate today. The mission is bigger than me, and knowing it keeps going provides a lot of peace. | **TURN 10 · TEMI ■ INTERNAL ADAPTATION**<br>It sounds like your faith provides a powerful source of comfort and strength for you. How has your faith helped you through the challenges you've faced?<br>**BILL**<br>Well, we're imperfect people living in an imperfect world, and we get weak sometimes. My faith helps me remember that there's strength to be found outside of just myself, especially on the hard days. |
| **TURN 11 · TEMI ■ CHALLENGES & DIAGNOSIS**<br>I truly appreciate you being so open with me, as that takes real bravery. If it feels okay, may we turn gently toward your health journey—could you tell me when you first began to notice any shifts in your memory or your thinking?<br>**BILL**<br>Sure, I can talk about that. I was still working as the Director of Veterans Affairs, and my job was very complex. I just started struggling to keep up with it all; things that were once easy became hard. | **TURN 11 · TEMI ■ INTERNAL ADAPTATION**<br>That perspective sounds like a powerful reminder that you're not alone in your struggles. What does finding strength outside of yourself mean to you personally?<br>**BILL**<br>It reminds me of all the people I helped at my desk who wanted to give up, and I helped them find a reason to keep going. I realized I needed to do the same for myself, for them, and for others like them. |

**✓ WELL TIMED — TEN TURNS OF RAPPORT FIRST** — “If it feels okay, may we turn gently toward your health” — asked after golf, advocacy, his wife Tammy, and the work they built together. Bill answers with the job he lost: Director of Veterans Affairs, “my job was very complex. I just started struggling to keep up.”

| | |
|---|---|
| **TURN 12 · TEMI ■ CHALLENGES & DIAGNOSIS**<br>It sounds like that was a really challenging time, especially with such a complex job. Could you tell me a little more about what that was like?<br>**BILL**<br>I went from being considered an expert in my field to suddenly not being able to do things. I couldn't multitask anymore, and it felt like my whole world narrowed down to just what was right in front of my face. It was frustrating and really scary. | **TURN 12 · TEMI ■ INTERNAL ADAPTATION**<br>It sounds like you found a deep connection between the help you gave others and the help you needed for yourself. What have you learned about yourself through that experience?<br>**BILL**<br>I learned that I still have value, that I can still contribute and make a difference for people. It makes you feel like you still matter, that you can do something that makes somebody smile, you know? It helped me feel good about myself again. |

| | |
| --- | --- |
| **TURN 13 · TEMI ■ CHALLENGES & DIAGNOSIS**<br>That sounds incredibly frustrating and frightening, especially with your world suddenly feeling so narrow. What stands out most when you think about that experience?<br>**BILL**<br>What stands out is the feeling of losing my identity. I went from having so many people needing me and relying on my expertise to just sitting at home, not knowing what to do with myself. It was a sudden and total change. | **TURN 13 · TEMI ■ EXTERNAL ADAPTATION**<br>That feeling of making someone smile and knowing you still matter sounds incredibly rewarding. What strengths have you discovered in yourself that you didn't realize you had before?<br>**BILL**<br>I never thought of myself as an artist, but I guess I discovered I have that in me. I just paint by numbers, but people seem to really like them. I also found out I'm a pretty good golfer, which was a surprise to me. |
| **TURN 14 · TEMI ■ CHALLENGES & DIAGNOSIS**<br>Losing that sense of identity and purpose all at once sounds like it would be a very jarring experience. How has that experience changed the way you think about yourself?<br>**BILL**<br>Well, it forced me to find a new purpose. I couldn't be that expert Director of Veterans Affairs anymore, so I had to figure out who I was now. I realized my new purpose was to be a voice for those who can't speak for themselves. | **TURN 14 · TEMI ■ EXTERNAL ADAPTATION**<br>It's wonderful that you've discovered new talents like painting and golfing that bring you joy and connect with others. How has finding these new interests affected you?<br>**BILL**<br>They gave me something to do, a reason to get up and get out of the house. With the golf, I started falling because of the Parkinsonism, but a group called Adaptive Golf Iowa helped me keep playing. It shows you can still do things, you just have to adapt. |
| **TURN 15 · TEMI ■ CHALLENGES & DIAGNOSIS**<br>It sounds like you found a powerful new direction for yourself in the face of that loss. What do you think you've learned about yourself through that experience?<br>**BILL**<br>I learned that I'm stronger than I thought. My worth wasn't tied to my job title; it's about who I am and the faith that gets me through. It showed me that even when you think you've lost everything, you can still find a new reason to get up in the morning. | **TURN 15 · TEMI ■ INTERNAL ADAPTATION**<br>It sounds like finding Adaptive Golf Iowa was a really important step in helping you continue doing something you love. What does adapting to these changes mean to you personally?<br>**BILL**<br>Adapting means you don't just give up and go sit in a corner. It means finding a way to keep living your life and not just focusing on what you've lost. You have to find new ways to do things so you can keep going. |

✓ **DEEP ENOUGH — EIGHT TURNS ON THE SAME THREAD** — The struggle at work (11) → “I went from being considered an expert in my field to suddenly not being able to do things” (12) → **“the feeling of losing my identity”** (13) → being forced to find a new purpose (14) → “I learned that I’m stronger than I thought. My worth wasn’t tied to my job title” (15).

| | |
| --- | --- |
| **TURN 16 · TEMI ■ CHALLENGES & DIAGNOSIS**<br>It's clear that you've discovered a deep well of strength and a core sense of self beyond your career. Looking back, do you feel you've changed in any way because of it?<br>**BILL**<br>I think I've become more aware of the people who are suffering and don't have a voice. I used to be focused on my field, but now I see all the communities that are being left behind and unheard. It changes your perspective on what's really important. | **TURN 16 · TEMI ■ RELATIONSHIPS**<br>That's a powerful way to look at it, focusing on finding new ways to keep living your life. What gives you the strength to keep finding those new ways?<br>**BILL**<br>My wife, Tammy, is a big part of that. She's right there with me, helping me find things I can still do, like when she introduced me to painting. We're a team, and we find our strength together in our faith. |
| **TURN 17 · TEMI ■ CHALLENGES & DIAGNOSIS**<br>That shift in perspective sounds like it has given you a much broader sense of mission. What has helped you adjust as things have changed?<br>**BILL**<br>Finding new things I can do has been key. I started painting, which is something I'd never done before. It gives me a way to express myself and feel productive again, even on days when I can't do much else. | **TURN 17 · TEMI ■ RELATIONSHIPS**<br>It sounds like having Tammy by your side as a teammate makes a huge difference in finding that strength. What makes your relationship with Tammy so special to you?<br>**BILL**<br>She keeps me grounded and knows when I need to rest, sometimes before I do. My brain gets tired easily, and Tammy's the one who helps manage the details of our day so I don't get overwhelmed. She's my partner in all of this. |
| **TURN 18 · TEMI ■ CHALLENGES & DIAGNOSIS**<br>It sounds like painting has become a new and valuable way for you to express yourself and feel productive. Has anything about who you are stayed the same despite these challenges?<br>**BILL**<br>My faith. We're a family of strong faith, and that hasn't changed. We're imperfect people in an imperfect world, and that's where I find my strength. | **TURN 18 · TEMI ■ RELATIONSHIPS**<br>It sounds like Tammy's support helps you stay balanced and focused on what's most important. In what ways has she supported you through your journey?<br>**BILL**<br>Well, when I'm working on a project like Dementia Map, she's the one who tells me it's time to stop for the day. She'll say, "That's enough for today, you need to rest." She helps me not push myself too hard, because this work is a marathon, not a sprint. |

**GENERAL — PENDING CLASSIFICATION (19–20)**

| | |
|---|---|
| **TURN 19 · TEMI ■ GENERAL (unrouted)**<br>It sounds like your faith provides a very steady and important foundation for you and your family. How do you see yourself today compared with when you were first diagnosed?<br>**BILL**<br>When I was first diagnosed, I felt hopeless and alone, like I had been sent home to die. Now, I see myself as a fighter, an advocate with a purpose. I'm thriving instead of just failing to thrive. | **TURN 19 · TEMI ■ RELATIONSHIPS**<br>It sounds like her voice is a really important guide for you, helping you pace yourself for the long journey ahead. How does having her there to help you not push too hard make you feel?<br>**BILL**<br>It makes me feel safe, like I have someone watching my back. It means I can focus on the work in front of me without having to worry about overdoing it, because I know she's got it covered. It's a relief, really. |
| **TURN 20 · TEMI ■ GENERAL (unrouted)**<br>That's a powerful way to describe the journey from feeling hopeless to becoming a fighter with a purpose. What has given you the strength to keep moving forward?<br>**BILL**<br>Honestly, it was hitting rock bottom. I was in my truck in the garage and thought about just going to sleep, but then I realized I could either do that, or I could get out and speak for all the people who couldn't speak for themselves. | **TURN 20 · TEMI ■ RELATIONSHIPS**<br>That feeling of safety and relief sounds incredibly comforting to have. When you think about Tammy, what does she help you remember about yourself?<br>**BILL**<br>She reminds me that I'm more than just a diagnosis. She knew me before all this, when I was a police officer and running Veterans Affairs, and she still sees that person. I'm still her husband, first and foremost. |

## RESILIENCE DISCUSSION — INTERNAL ADAPTATION (21–37)

| | |
|---|---|
| **TURN 21 · TEMI ■ INTERNAL ADAPTATION (routed)**<br>That moment sounds like it was a turning point that completely changed the direction of your life. What was going through your mind when you decided to get out of the truck?<br>**BILL**<br>I thought about my mom and how she suffered for thirty years, and all the people like her. I realized that if I was gone, I couldn't help them. I knew I had to use this disease to make a difference for others who were living in the dark like I was. | **TURN 21 · TEMI ■ RELATIONSHIPS**<br>It's wonderful that she helps you see that the core of who you are has always been there. What is something you appreciate most about Tammy?<br>**BILL**<br>I appreciate that she doesn't treat me like I'm broken. We're a team, and we find our strength together in our faith to get through this. It's not just me, it's us. |
| **TURN 22 · TEMI ■ INTERNAL ADAPTATION (routed)**<br>It sounds like your mother's experience and the suffering of others became a powerful motivation for you. Could you tell me a little more about what it was like to make that decision to fight?<br>**BILL**<br>It was a decision to turn my pain into a purpose. I just decided right then that if I was going to live with this, I was going to make it mean something by helping others navigate this broken system. It was that simple, really. | **TURN 22 · TEMI ■ RELATIONSHIPS**<br>It sounds like being a team with her gives you both a powerful source of strength to face challenges together. If you could thank Tammy for one thing, what would it be?<br>**BILL**<br>I'd thank her for starting me painting last Christmas. It was just meant to be something to do to occupy my mind, but it really gave me a sense of purpose again. |
| **TURN 23 · TEMI ■ INTERNAL ADAPTATION (routed)**<br>That decision to turn your pain into a purpose sounds incredibly powerful and clear. What strengths have you discovered in yourself that you didn't realize you had before?<br>**BILL**<br>I guess I didn't realize how powerful it could be to just tell my story, even the ugly parts. It turns out being that blunt and honest about what it's like gives other people hope and makes them feel less alone. It's a different kind of strength than I used in my old job. | **TURN 23 · TEMI ■ EXTERNAL ADAPTATION**<br>It sounds like that simple act of introducing you to painting became a really meaningful gift for you. How has that new sense of purpose from painting helped you stay resilient?<br>**BILL**<br>Well, I started posting the pictures on Facebook to show that people living with dementia can still do things. The art is a way to raise money, sure, but it's also about showing others you can still contribute and make somebody smile. It helps fight the stigma. |
| **TURN 24 · TEMI ■ INTERNAL ADAPTATION (routed)**<br>It sounds like you've found a new kind of strength in being so open and honest with others. What has surprised you most about how sharing your story has helped people?<br>**BILL**<br>What's surprised me is how many people from all over feel the exact same way. I once had a lady from Alaska reach out because she heard my story and said, "That's exactly how I feel." It just shows you how many people are out there suffering in silence. | **TURN 24 · TEMI ■ EXTERNAL ADAPTATION**<br>It's wonderful that you've turned your art into a way to fight stigma and inspire others. What does it feel like to know your paintings are helping other people?<br>**BILL**<br>It feels good, like you're changing how people see this disease. I have this dream of putting on an art show for people with dementia, because I think it would shock people and help overcome a lot of stigmas. It shows we're still here, still creating. |
| **TURN 25 · TEMI ■ INTERNAL ADAPTATION (routed)**<br>It's powerful how connecting with someone so far away could validate your own experience. What gives you confidence when you face new challenges now?<br>**BILL**<br>My military and police background taught me to face challenges head-on, so I apply that same mindset to this disease. You assess the situation, figure out what you can do, and then you just get started. It's about taking action, not just sitting back. | **TURN 25 · TEMI ■ INTERNAL ADAPTATION**<br>That dream of an art show sounds like a beautiful way to show the world the creativity and strength that exists. What do you hope people would understand from seeing that art show?<br>**BILL**<br>I hope they'd understand that a dementia diagnosis doesn't mean your life is over. We can still live with purpose and do things that are beautiful and meaningful. We're not just waiting around for the end. |

| | |
|---|---|
| **TURN 26 · TEMI ■ INTERNAL ADAPTATION (routed)**<br>It sounds like that training gives you a very practical and decisive way to approach things. When things become difficult now, what helps you keep going?<br>**BILL**<br>I think about all the people who don't have a voice, especially in underserved communities like the African American community. Knowing they are suffering in silence and I can do something to help them... that's what keeps me going on the hard days. It puts my own struggles into perspective. | **TURN 26 · TEMI ■ EXTERNAL ADAPTATION**<br>That's a powerful message about living with purpose and creating beauty, even in the face of a diagnosis. What does living with purpose mean to you personally?<br>**BILL**<br>To me, living with purpose means speaking up for those who cannot speak for themselves. It's about making sure that the people who are suffering in silence, like in the African American community, are heard. |
| **TURN 27 · TEMI ■ INTERNAL ADAPTATION (routed)**<br>It's clear that focusing on helping others gives you a powerful sense of purpose and perspective. What are you most proud of about how you've handled these changes in your life?<br>**BILL**<br>I'm most proud that I made the choice to get out of that truck and become an advocate. I turned that pain and despair into a purpose to help others. That decision changed everything. | **TURN 27 · TEMI ■ INTERNAL ADAPTATION**<br>It sounds like making sure those voices are heard is a very important mission for you. What inspired you to focus on advocacy for the African American community?<br>**BILL**<br>I've learned that they are a community that really suffers in silence. They don't always trust the medical system, so they often don't get the help they need, and I want to help change that. |

✓ **GOING DEEPER — THE SAME MATERIAL, BETTER PLACED** — “I’m most proud that I made the choice to get out of that truck and become an advocate.” The classifier reads this as **Internal Adaptation**. Monolithic surfaced the same episode at its turn 5 and it read as External Adaptation. Identical event, different meaning, because seventeen turns of one dimension had built toward it.

| | |
|---|---|
| **TURN 28 · TEMI ■ INTERNAL ADAPTATION (routed)**<br>That decision sounds like it was a true turning point that transformed your life's direction. Looking back, how do you think you've grown through this experience?<br>**BILL**<br>I think I've grown by learning what's really important. It's not about being an expert or having a fancy title; it's about being there for other people and using what you've been given to help. My priorities have completely changed. | **TURN 28 · TEMI ■ EXTERNAL ADAPTATION**<br>That sounds like a very important and compassionate goal, to help a community that may not have the support they need. What do you hope to achieve by working to change that?<br>**BILL**<br>I want to make sure the resources that exist actually get to them, to their kitchen tables where families need them. It's about taking their hand and walking them through the resources that are available, instead of leaving them to figure it out on their own. |
| **TURN 29 · TEMI ■ INTERNAL ADAPTATION (routed)**<br>It sounds like you've discovered a much deeper and more meaningful sense of purpose through this journey. If someone newly diagnosed asked you for advice, what would you tell them based on what you've learned about yourself?<br>**BILL**<br>I'd tell them they have to find resources and people to connect with right away, because the doctor probably won't help you do it. Don't go home and wait to fail; you have to get connected and find a way to live with purpose from day one. It's not that hard, you just have to get started. | **TURN 29 · TEMI ■ INTERNAL ADAPTATION**<br>It sounds like you want to create a path of support that makes it easier for families to access the help they need. What has helped you build the confidence to take on such an important mission?<br>**BILL**<br>I watched my mother live with dementia for nearly 30 years, and my uncle had Lewy body and Parkinson's. I saw what they and their families went through, and I knew I couldn't just sit back and let that keep happening to others. |
| **TURN 30 · TEMI ■ INTERNAL ADAPTATION (routed)**<br>That's powerful advice about taking action and finding your purpose from the very beginning. What gives you hope when you think about the future?<br>**BILL**<br>I don't find hope in a cure, because I don't think one is coming in my lifetime. My hope comes from seeing the advocacy work grow and knowing we're building something that will help people long after I'm gone. It's about making the path easier for the next person who gets this diagnosis. | **TURN 30 · TEMI ■ INTERNAL ADAPTATION**<br>It sounds like witnessing what your family members went through gave you a powerful motivation to act. How has that experience shaped the way you approach your advocacy work today?<br>**BILL**<br>It shaped my belief that we have to get help to people from the day of diagnosis. My mother went misdiagnosed for ten years, and by then, a lot of damage was done. My advocacy is about making sure resources aren't just out there, but that they get to the kitchen table where families need them right away. |

✓ **ON TOPIC** — Across the routed phase Bill stays inside one dimension: turning pain into purpose, the military background, people suffering in silence, hope that is not a cure, “I don’t see myself as a patient.” Where it strays it strays one step, into External Adaptation, never off the subject.

| | |
|---|---|
| **TURN 31 · TEMI ■ INTERNAL ADAPTATION (routed)**<br>It sounds like you've found a very meaningful and lasting source of hope in the work you're doing for others. What does it feel like to know you're making the path easier for the next person?<br>**BILL**<br>It feels like a great responsibility, but in a good way. It's what I'm supposed to be doing. I feel like I'm fulfilling the new mission I was given. | **TURN 31 · TEMI ■ INTERNAL ADAPTATION**<br>That experience of your mother's misdiagnosis clearly had a profound impact on your mission to ensure timely help. What have you learned about yourself through this advocacy work?<br>**BILL**<br>I've learned that the skills I used my whole career as a police officer and veterans director are still there. It's just a different fight now, but it's the same me, solving problems for people who need help. |

| | |
| --- | --- |
| **TURN 32 · TEMI ■ INTERNAL ADAPTATION (routed)**<br>It sounds like a profound sense of duty and purpose guides you in your work. Has anything about the way you see yourself changed since you started this advocacy work?<br>**BILL**<br>Yes, it has. I don't see myself as a patient just sitting at home anymore. Now I see myself as an advocate, a painter, a golfer... a person who can still contribute and do things. | **TURN 32 · TEMI ■ INTERNAL ADAPTATION**<br>It's wonderful that you've found a way to use your lifelong skills to help others in this new chapter. How does using those skills help you feel like yourself?<br>**BILL**<br>Because it reminds me that the disease didn't take away who I am. I'm not just a diagnosis. I'm still the guy who knows how to navigate systems and fight for people who need it. |
| **TURN 33 · TEMI ■ INTERNAL ADAPTATION (routed)**<br>It's wonderful that you see yourself in so many positive and active roles beyond just being a patient. What parts of yourself feel the same as they did before your diagnosis?<br>**BILL**<br>My core way of thinking, I think. Being a veteran and a police officer taught me to be direct and just get things done. That part of me hasn't changed at all. | **TURN 33 · TEMI ■ INTERNAL ADAPTATION**<br>It's clear that holding onto that part of yourself is incredibly important. What parts of yourself feel the same as before you were diagnosed?<br>**BILL**<br>My faith feels the same, maybe even stronger now. We're a family of strong faith, and that's been a constant for us through all of this. It's where I find my strength on the days I feel weak. |
| **TURN 34 · TEMI ■ INTERNAL ADAPTATION (routed)**<br>It sounds like that direct and action-oriented mindset is a very steady part of who you are. Has anything about yourself surprised you during this journey?<br>**BILL**<br>I guess I was surprised that I could pick up new things like painting and golf and actually be good at them. I never did either of those things before, but it turns out I have a talent for them. It shows you that you can still learn and grow, even with this disease. | **TURN 34 · TEMI ■ INTERNAL ADAPTATION**<br>It sounds like your faith has been a steady anchor for you throughout your journey. What is it about your faith that helps you feel understood?<br>**BILL**<br>My faith accepts that we are imperfect people living in an imperfect world. It doesn't expect me to be perfect, which is a relief because some days are a real struggle, and I don't feel like myself. |
| **TURN 35 · TEMI ■ INTERNAL ADAPTATION (routed)**<br>It's great that you've discovered new talents and a capacity to learn and grow. What have you learned about yourself through trying these new things?<br>**BILL**<br>I've learned that you don't have to lose your self-worth just because you lose a job title. When I posted a painting on Facebook, it was to show other people that you can still do things and contribute. It showed me my worth wasn't gone, it just had to be found in a new way. | **TURN 35 · TEMI ■ INTERNAL ADAPTATION**<br>That feeling of being accepted for who you are, even on difficult days, sounds like a great comfort. How does that acceptance help you when you're having a day where you don't feel like yourself?<br>**BILL**<br>It gives me permission to just be. On days when my brain gets tired and I don't want to eat or drink, I don't have to feel guilty about it. It helps me to not give up, just to rest. |
| | **REFLECTION** |
| **TURN 36 · TEMI ■ INTERNAL ADAPTATION (routed)**<br>That's a powerful realization about finding your worth in new ways. What was going through your mind when you decided to share that painting with others?<br>**BILL**<br>I was thinking that I had to show people that just because you have a dementia diagnosis, it doesn't mean you're done. I wanted to prove, to myself and others, that you can still contribute and do things that make you feel good. It was my way of fighting back against the idea that you're just supposed to fade away. | **TURN 36 · TEMI ■ REFLECTION / CLOSING**<br>Thank you for sharing that with me. It sounds like a great comfort to know you can just be yourself, without guilt, and have permission to rest. We've now reached the end of our conversation. Before we finish, I'd like to take a moment to reflect on what we've talked about today. You've shown incredible strength in turning a life-altering diagnosis into a new purpose as an advocate, refusing to let the disease define you. You've adapted by finding new talents like painting and golfing, and you've built a powerful team with your wife, Tammy, to face challenges together. Your faith and the memory of your family's struggles have given you the drive to fight for others, ensuring that help reaches those who need it most. As you reflect on everything we've discussed today, how does it feel to think about your experiences and your resilience? Did you notice how resilient you've been?<br>**BILL**<br>I hadn't really thought of it in that word, "resilient." We just do what we have to do to keep going, to find a way to live with purpose. But hearing you say it all back... it makes you feel good about yourself again. |
| | **CLOSING** |
| **TURN 37 · TEMI ■ INTERNAL ADAPTATION (routed)**<br>It sounds like sharing that painting was a very intentional act of defiance and proof of your own capabilities. Could you tell me a little more about what it felt like to create that piece of art?<br>**BILL**<br>It felt peaceful, actually. When I'm painting, the tremor in my hand stops and my mind clears. For that bit of time, I'm just focused on the canvas and nothing else. | **TURN 37 · TEMI ■ REFLECTION / CLOSING**<br>It's so powerful to hear you say that. It's wonderful that seeing all the pieces of your journey come together in that way can bring you that feeling of goodness about yourself. Thank you for talking with me today. I really enjoyed our conversation and learned so much from you. I'm now going to hand things over to my friends so they can continue the research. Thank you, and goodbye! |
| **REFLECTION** | |

**TURN 38 · TEMI ■ REFLECTION / CLOSING**

Thank you for sharing that, it's so interesting that painting can be a peaceful experience for you. We've now reached the end of our conversation. Before we finish, I'd like to take a moment to reflect on what we've talked about today. You've shown incredible resilience by transforming a moment of profound despair into a lifelong mission to advocate for others. Instead of letting your diagnosis define you, you found new ways to contribute, from taking up painting and golf to building a movement for change. You've consistently found purpose and strength, not just in your own faith and your partnership with Tammy, but in fighting for the countless others who are suffering in silence. As you reflect on everything we've discussed today, how does it feel to think about your experiences and your resilience? Did you notice how resilient you've been?

**BILL**

I don't really think of it as being resilient, I guess. I just see it as doing what needed to be done. It's the mission that keeps you moving forward, not any special quality in me.

## CLOSING

**TURN 39 · TEMI ■ REFLECTION / CLOSING**

That's a really powerful way to see it — that the mission itself is what drives you forward, not any personal quality. Thank you for talking with me today. I really enjoyed our conversation and learned so much from you. I'm now going to hand things over to my friends so they can continue the research. Thank you, and goodbye!

%
}{%
  ...placeholder...
}

\end{document}